\pdfoutput=1
\documentclass[11pt,a4paper]{article}
\usepackage[T1]{fontenc}
\usepackage[utf8]{inputenc}
\usepackage{mathptmx}
\usepackage[scaled=0.92]{helvet}
\usepackage{courier}
\usepackage{microtype}
\usepackage[margin=1in]{geometry}

\usepackage{amsmath,amssymb}
\usepackage{graphicx}
\setkeys{Gin}{keepaspectratio}
\usepackage{booktabs,longtable,array,calc}
\usepackage{float}
\usepackage{caption}
\usepackage[hidelinks]{hyperref}
\usepackage{newunicodechar}
\newunicodechar{–}{--}
\newunicodechar{—}{---}
\newunicodechar{§}{\S}
\newunicodechar{′}{\ensuremath{'}}
\newunicodechar{″}{\ensuremath{''}}
\newunicodechar{‴}{\ensuremath{'''}}
\newunicodechar{⁗}{\ensuremath{''''}}
\newunicodechar{±}{\ensuremath{\pm}}
\newunicodechar{−}{\ensuremath{-}}
\newunicodechar{×}{\ensuremath{\times}}
\newunicodechar{≥}{\ensuremath{\ge}}
\newunicodechar{≤}{\ensuremath{\le}}
\newunicodechar{°}{\ensuremath{^\circ}}
\newunicodechar{Δ}{\ensuremath{\Delta}}
\newunicodechar{→}{\ensuremath{\to}}
\newunicodechar{∞}{\ensuremath{\infty}}
\newunicodechar{≈}{\ensuremath{\approx}}
\newunicodechar{≠}{\ensuremath{\ne}}
\newunicodechar{·}{\ensuremath{\cdot}}

\title{Rate, class, and the missing conserved quantity in language models: contraction, metastability and a measured memory horizon}
\author{R. Yellin Bergovoy\thanks{Corresponding author: rony@kmslh.com}, Y. David, D. Gower\\[3pt]
\normalsize Core AI Research, KMS Lighthouse, Israel}
\date{24 December 2026}
\begin{document}
\maketitle
\begin{abstract}
An autoregressive model run on its own output accumulates error as $e(T) \le \varepsilon \sum_{k<T} \delta^k$: the per-step error $\varepsilon$, which training controls, sets the rate, and the contraction coefficient $\delta$ of the model's own kernel, which it does not, sets the class — growth as $T\varepsilon$ on horizons shorter than the mixing time, saturation beyond it. A label conserved exactly while everything else mixes gives long memory and bounded error at once, and for a finite chain the converse holds: what is never forgotten is a conserved quantity. The same division — a local rule sets the rate, a structural property sets the class, and improving the rate never changes the class — holds over depth, where the normalization scheme of a residual network decides whether activations grow exponentially, linearly or not at all. On the interacting-particle model of a transformer the two time scales are in closed form: the antipodal two-cluster state is a saddle with $d - 1$ unstable directions and escape rate $\lambda_u = 2g\,\sigma(-2\beta)$, so its lifetime grows as $e^{2\beta}$ in the inverse temperature of the softmax and does not depend on the dimension; the computed eigenvalue agrees to four digits, and away from that state the lengths of the metastable plateaus are the drift times of the same two-cluster equation, to a median of ten per cent. On trained language models, under rules fixed before the runs, an unbounded residual stream carries a perturbation $5.6$–$27$ times further than a renormalized one, as growth of the stream, not sensitivity; a value committed in context is recovered at $0.91$–$0.99$ while its text is in the window, at $0.55$–$0.69$ one window-length after it has left, and at chance by ten, in seven models of four families and at every size, decoder and window length tested; in six of the seven the one-hop trace is mostly the model's own restatement, read back by copying, and in the seventh a trace of $0.6$ that restatement does not carry lasts two window-lengths. Scaling improves the rate and leaves the class. Our hypothesis is that the quantity a language model must conserve is the set of commitments already made in its context; present models carry none of it beyond one or two window-lengths, and that is the baseline.
\end{abstract}
\hypertarget{introduction}{%
\section{1. Introduction}\label{introduction}}

A local rule sets a rate; the structure it runs in sets the growth class; and no improvement of the rule moves the system from one class to another. This is the one claim of this paper. It is elementary, it is the same statement at three levels of description, and it says what scaling does and why it meets a wall --- the small-exponent argument of {[}1{]}, the argument from physics of {[}2{]}: scaling improves the rate within a class, and the wall is the class. Over \emph{depth}, a residual network's normalization scheme decides whether the state can grow exponentially, linearly, or not at all, and the gain of a layer sets the rate inside that class (§2.1). Over \emph{position}, the per-step error of an autoregressive model sets the rate at which error accumulates, and how much the model forgets on the contexts it generates for itself --- which the objective does not reach --- decides whether it accumulates at all (§2.2). In \emph{physics}, a conserved quantity is exactly the information that survives mixing (§2.3). Beneath the three levels is one mechanism. A class exists when the system has two clocks --- a fast one on which everything mixes and a slow one on which something survives --- and the slow clock is set by structure; improving the rate does not change their separation. The exact statements below are the limit in which the slow clock stops; the computed model (§4.2) has both clocks in closed form; the trained models (§4.3) have the slow one only as storage --- the text held in the window, by the context or by the model's own restatement, and read back by copying.

Two things are borrowed from statistical mechanics, and it matters which. The first is an identity. The softmax,

\[p_i = \frac{e^{\beta s_i}}{\sum_j e^{\beta s_j}}, \tag{1}\]

with \(s_i\) the scores --- in attention {[}33{]}, the dot product of a query with a key --- and \(\beta\) the inverse temperature, is the Boltzmann distribution with the score as minus the energy: the maximum-entropy distribution under a single constraint, on the mean score {[}3{]}. \(\beta\) sets how sharply the weight concentrates on the largest score --- \(\beta \to 0\) gives the uniform distribution, \(\beta \to \infty\) the maximum alone --- and that one parameter will turn out to set the separation of the two clocks in §4.2. The identity is exact and demands nothing --- using (1) does not oblige one to conserve anything; it only makes one question natural, what is conserved as the state evolves, to which the answer in present architectures is: nothing in particular. The second borrowing does the work. In a many-body system the densities of conserved quantities are the slow variables; everything else relaxes on a microscopic time, and there is one transport equation for each conservation law {[}4{]}. The picture to hold is a gas, whose temperature is stable while its molecules are chaotic. For a finite chain the picture is a theorem (§2.3); beyond that it is a picture, and nothing below depends on more.

What is known and what is new. The bound of Proposition 2 is of a standard form {[}9{]}, and the norm bounds over depth and the role of conservation laws in hydrodynamics {[}4{]} are textbook; the metastability of the particle model was posed in {[}5{]} and proved in {[}48{]}, the instability of the antipodal state is shown for the causally masked flow in {[}46{]}, and the formula for its spectrum at unit gain is that of {[}47, Lemma 10{]}, evaluated at the identity value map, outside the assumption under which it is proved there. Four things are added. First, the division itself --- rate and class --- stated once at three levels, with its form on a finite window, where the class is a separation of two clocks (§2.2, §2.4). Second, a criterion: memory that outlasts mixing is a conserved quantity, so asking for long memory is asking what is conserved (§2.3). Third, the two clocks of the particle model in closed form, with the range in which the formula holds (§4.2). Fourth, a measurement: the consequence of the bound for a language model is elementary, and it had not been measured on the model's own continuation; a value committed in context is at chance ten window-lengths later, in seven models of four families (§4.3). What is not done is to build the conserved quantity: §5.1 names it, and an architecture that carries it is outside this paper (§5.3). The closest prior work measures the non-normal transient of trained transformers {[}6{]}, argues intractability from the smallness of the scaling exponents {[}1{]}, and separates stability from recall on a fixed stream {[}42{]}; none supplies the class argument. §2 states the three levels, §3 the model as a dynamical system, §4 a minimal model and the trained-model measurements, §5 the hypothesis of which quantity to conserve.

\hypertarget{rate-and-class-at-three-levels}{%
\section{2. Rate and class at three levels}\label{rate-and-class-at-three-levels}}

\hypertarget{activations-over-depth}{%
\subsection{2.1 Activations over depth}\label{activations-over-depth}}

Let tokens \(x_i \in \mathbb{R}^d\) evolve under attention with row-stochastic weights \(A_{ij} \ge 0\), \(\sum_j A_{ij} = 1\), and gain \(g\), under three normalization schemes:

\[\begin{aligned}
\text{(U)}\quad & \dot x_i = g\sum_j A_{ij}(x)\,x_j, \\
\text{(C)}\quad & \dot x_i = g\sum_j A_{ij}(y)\,y_j, \qquad y_i = \frac{x_i}{\|x_i\|}, \\
\text{(I)}\quad & \dot x_i = g\,P_{x_i}\sum_j A_{ij}(x)\,x_j,
\end{aligned} \tag{2}\]

with \(P_x = I - xx^{\top}/\|x\|^2\) the orthogonal projector onto the tangent space at \(x\) (for unit tokens, \(I - xx^{\top}\) as in {[}5{]}). (U) has no normalization. (C) is the pre-norm arrangement of §3, eq. (4): attention reads a unit-norm \emph{copy} and writes into a state that accumulates. (I) projects the flow onto the tangent space of the sphere through \(x_i\), so \(\|x_i\|\) is conserved by the dynamics. In words: each token moves, at speed \(g\), toward the attention-weighted average of the others, \(D_i = \sum_j A_{ij} x_j\); the three schemes differ only in what is averaged --- the tokens or their unit copies --- and in whether the move may change the token's length. Write \(M(t) = \max_i \|x_i(t)\|\).

\textbf{Proposition 1.} \emph{Under (U), \(M(t) \le M(0)\,e^{gt}\); under (C), \(\|x_i(t)\| \le \|x_i(0)\| + gt\); under (I), \(\|x_i(t)\| = \|x_i(0)\|\). The first bound is attained when all tokens are equal, the second when all unit copies \(y_i\) are equal.} (Proof: Appendix A.)

The gain sets the rate inside each class; the scheme sets the class; no value of \(g\) moves a scheme across. The measured growth in §4.2 realizes these three classes, at every token dimension and token count tested.

\hypertarget{error-over-position}{%
\subsection{2.2 Error over position}\label{error-over-position}}

Autoregressive generation is a second iterated map, over position: the model's output is its next input. With a finite context window of \(W\) tokens the process is a Markov chain on windows. Let \(P\) be the true kernel and \(Q\) the model's --- \(P(h, \cdot)\) the distribution of the next window given the window \(h\) --- with \(\sup_h \mathrm{TV}\big(P(h,\cdot), Q(h,\cdot)\big) \le \varepsilon\), \(\mathrm{TV}(p, q) = \tfrac12\sum_i |p_i - q_i|\) the total-variation distance, the largest difference the two distributions can assign to any event: \(\varepsilon\) is the per-step error, which the training objective controls. Let \(e(T) = \mathrm{TV}(\mu P^T, \mu Q^T)\) be the error at step \(T\) --- the distance between the two laws of the window after \(T\) steps from an initial law \(\mu\). Let

\[\delta(Q) = \sup_{h,h'} \mathrm{TV}\big(Q(h,\cdot), Q(h',\cdot)\big)\]

be the Dobrushin coefficient of the model's kernel {[}7, 8{]}: \(\delta = 1\) if some pair of contexts leads to disjoint futures, \(\delta < 1\) if every context is partly forgotten in one step; \(1 - \delta\) is the rate at which the chain relaxes, the analogue of a spectral gap.

\textbf{Proposition 2.} \emph{\(e(T) \le \varepsilon \sum_{k=0}^{T-1} \delta^k\). Hence \(e(T) \le T\varepsilon\) always, and \(e(T) \le \varepsilon/(1-\delta)\) whenever \(\delta < 1\).}

Bounds of this form are standard {[}9{]}; we state the simplest (proof: Appendix A). Its content here is the division of labour. The objective controls \(\varepsilon\), and scaling reduces the loss, as a power law in model size, data and compute {[}36{]}, and \(\varepsilon\) with it. In the objective's own units: the training loss is the cross-entropy, the log-perplexity, and its excess over the entropy rate of the true process is the mean over contexts of the Kullback--Leibler divergence \(\mathrm{KL}\big(P(h,\cdot)\,\|\,Q(h,\cdot)\big)\); by Pinsker's inequality, \(\mathrm{TV} \le \sqrt{\mathrm{KL}/2}\), so lowering perplexity lowers the per-step error, on average over training contexts --- and the contexts a model generates for itself need not be training contexts {[}12{]}, the mismatch between next-word training and whole-sequence generation that makes generation brittle {[}38{]}. Measured on the quality of the text, the mismatch is small and does not grow with the length of the prefix, and generation recovers from a corrupted prefix within a few tens of tokens {[}44{]}: the surface mixes, as §2.2 says it must on a finite window. What §4.3 measures is whether a stated fact survives that mixing. The objective reaches \(\delta\) only through \(\varepsilon\) --- by the triangle inequality \(|\delta(Q) - \delta(P)| \le 2\varepsilon\) --- and the \(\varepsilon\) in the bound is the supremum, which the average does not control, so \(\delta(Q)\) on the contexts the model generates for itself is where the class lives. \(\delta < 1\) puts the model in the contracting class; at \(\delta = 1\) the class depends on whether the error is confined to a conserved sector (§2.3): the bound \(T\varepsilon\) is approached by a kernel that never forgets (Fig. 1a), and the error is \(O(1)\) when the kernel forgets everything but the sector label (Proposition 3). The two pull against each other, because a model that carries information across a long context is a model with \(\delta\) near \(1\): the property that makes it useful permits the accumulating class --- and realises it unless the memory is a conserved sector (§2.3).

On a window chain the one-step coefficient is uninformative: two windows that differ anywhere but in their first position have disjoint successors, so \(\delta(Q) = 1\) for every model, and the coefficient that carries information is that of the \(W\)-step kernel, \(\delta_W = \delta(Q^W)\), which compares windows with no token in common. For a softmax output under pure sampling --- every token drawn from the model's full next-token distribution --- every window is reachable from every window in \(W\) steps, so \(\delta_W < 1\) strictly (in exact arithmetic; floating-point underflow can zero a transition, which changes nothing measured), and Proposition 2 applied to \(Q^W\) gives \(e(T) \le W\varepsilon/(1 - \delta_W)\) for \(T\) a multiple of \(W\) (otherwise plus at most \((T \bmod W)\varepsilon\)): on a finite window every model is, asymptotically, in the contracting class. The content of the dichotomy is then a separation of two clocks. The mixing time of the model's own chain, of order \(W/(1 - \delta_W)\), is the slow one, and it is what the objective does not control; on horizons shorter than it the error accumulates as \(T\varepsilon\), on longer ones it saturates, and a model that carries information across a long context is one whose mixing time exceeds the horizon of use.

An independent description of error on deterministic, repetitive tasks --- list reversal, arithmetic, Tower of Hanoi, each held within one context --- was fitted by Raju and Netrapalli {[}49{]}: accuracy falls with task length \(c\) as an incomplete-gamma function of a per-token noise rate \(r\), which sets the length at which errors appear, and an exponent \(q\), which alone sets the power-law tail (\(a \propto c^{-q}\) at their \(\alpha = 1\); their eq. (29)). The split is the one made here, and the regime is the first branch above: their fixed attention parameters carry an early key error into every later step (their Appendix A.3), so the written output is a state that is never forgotten and the error accumulates without saturating, at any exponent of \(c\). Whether \(q\) is structural in our sense is open; on their fits it varies with model and prompt (\(0.24\)--\(13.9\)), so we make no class claim, and the test is the one of §4.3 --- a scale sweep within one architecture family at fixed task and prompt.

Figure 1a shows both classes on \(8\)-state chains. For a kernel that never forgets (\(\delta = 1\), a deterministic cycle with a wrong successor at rate \(\varepsilon\)), the error tracks the bound \(T\varepsilon\) until total variation saturates: \(e(10) = 0.096\) against \(T\varepsilon = 0.10\), \(e(50) = 0.39\) against \(0.50\). Halving \(\varepsilon\) halves the curve at every \(T\) before saturation and leaves its growth unchanged. For a mixing kernel (\(\delta \approx 0.63\)) the error is flat from the first steps, \(e(400) = 0.0047\) against the bound \(0.027\), and halving \(\varepsilon\) roughly halves the plateau (\(0.0047 \to 0.0020\)). Reducing \(\varepsilon\) is what training and scaling do; it moves the curve, not its class.

\hypertarget{memory-that-survives-mixing}{%
\subsection{2.3 Memory that survives mixing}\label{memory-that-survives-mixing}}

The tension in Proposition 2 is resolved by the structure physics uses.

\textbf{Proposition 3.} \emph{Let the state carry a label \(\ell\) with at least two values that both \(P\) and \(Q\) conserve exactly, and let \(Q\) restricted to each label sector have Dobrushin coefficient \(\delta_\ell < 1\). Then \(\delta(Q) = 1\) --- the chain never forgets \(\ell\) --- and yet \(e(T) \le \varepsilon/(1 - \max_\ell \delta_\ell)\), \(O(1)\), while the law of \(\ell\) is reproduced exactly for all \(T\).} (Proof: Appendix A.)

A conserved quantity is memory that survives mixing: it is carried exactly while everything else is forgotten. Figure 1b shows the two ways of being wrong by one percent. A kernel that conserves the label and errs by \(\varepsilon = 10^{-2}\) within sectors has \(e(400) = 0.004\) and reproduces the label mass to six digits (\(0.362544\)). A kernel that errs only by leaking \(10^{-2}\) of mass \emph{across} sectors has \(e(400) = 0.137\) and drifts the label mass from \(0.363\) to \(0.500\): it forgets what had to be remembered. At \(T = 400\) a one-percent violation of the invariant costs thirty-four times a one-percent error in everything else.

\begin{figure}
\centering
\includegraphics[width=\linewidth,keepaspectratio]{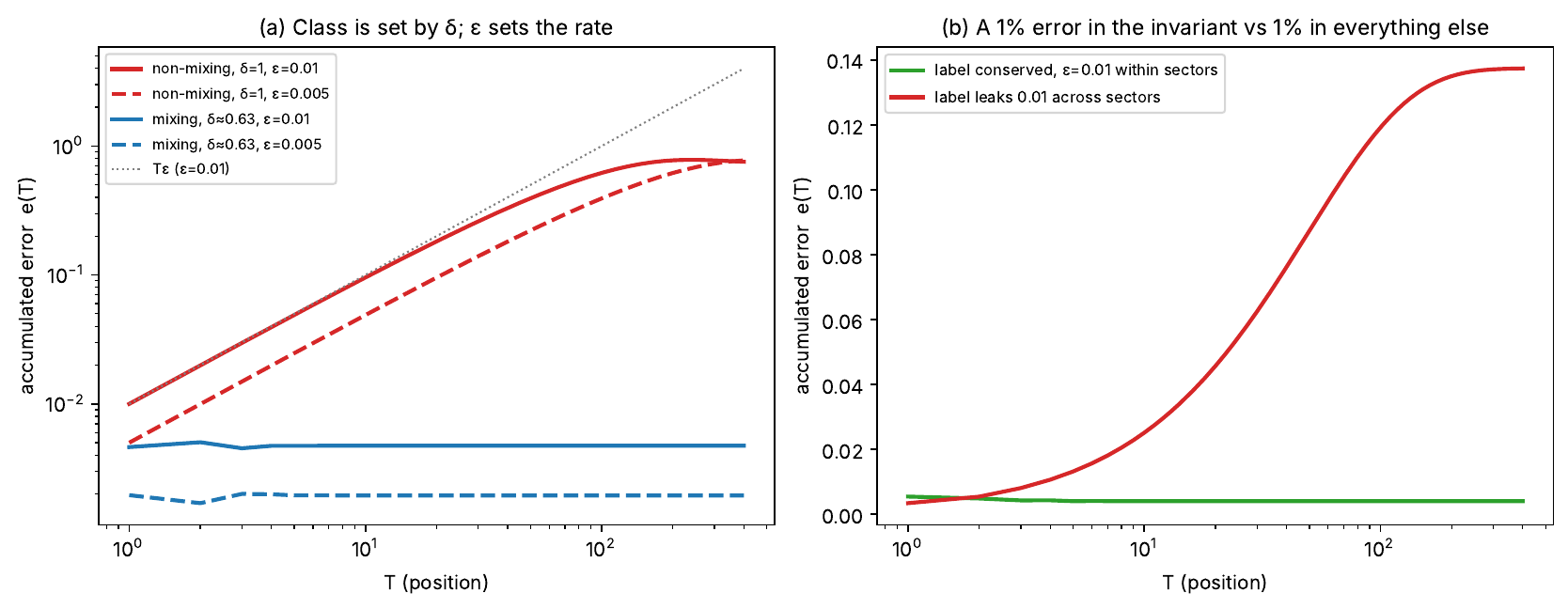}
\caption{\textbf{Fig. 1.} (a) Accumulated error \(e(T)\) on a log--log scale for a kernel that never forgets (\(\delta = 1\)) at \(\varepsilon = 0.01\) and \(0.005\), for a mixing kernel (\(\delta \approx 0.63\)) at the same two \(\varepsilon\), and the bound \(T\varepsilon\). (b) Error on a linear scale against \(T\) on a log scale: a kernel that conserves the label and errs by \(10^{-2}\) within sectors, against one that leaks \(10^{-2}\) of mass across sectors. From \texttt{toy\_markov2.py}.}
\end{figure}

\textbf{Corollary (inversion).} \emph{Under the hypotheses of Proposition 3, within each sector \(Q\) has a unique stationary law \(\pi_\ell\) and \(\mu Q^T \to \sum_\ell m_\ell\,\pi_\ell\), where \(m_\ell\) is the initial mass of sector \(\ell\). The long-run state depends on the initial condition only through the conserved label.} (Proof: Appendix A.)

For a finite state space the converse holds, so the slogan is a theorem.

\textbf{Remark (converse).} \emph{For a finite chain, \(\delta(Q^k) = 1\) for every \(k\) if and only if \(Q\) has at least two closed communicating classes, or a closed class of period \(\ge 2\). In the first case the class label is a function of the state that the dynamics conserves exactly once the chain has entered a closed class; in the second, a cyclic index advances deterministically.} (A closed class is a set of states the chain cannot leave, communicating when every state in it reaches every other; its period is the greatest common divisor of the return times, and a class of period one is aperiodic. Proof: Appendix A.) In a finite system, information that is never forgotten \emph{is} a conserved quantity, once the chain has entered a closed class. A language model with a finite window and vocabulary has a single closed class (§2.2), and it is aperiodic --- a window returns to itself in \(W\) steps and in \(W + 1\) --- so what it conserves it conserves on a horizon. A sector that leaks on a scale longer than the horizon is metastability, computed in §4.2; §4.3 looks for it on trained models and finds none for the value.

Here the vocabulary of §1 is exact rather than borrowed: the sectors are the ergodic components of the chain, \(1 - \delta_\ell\) is the relaxation rate within each, \(\pi_\ell\) is what everything else relaxes to, and the label is the slow mode --- the one quantity with no relaxation rate at all, as a conserved density is in {[}4{]}. The correspondence is the finite-chain one and no more; nothing below requires a language model to be at equilibrium or to have a temperature.

The conserved label has a number. Let \(X_T\) be the state at step \(T\), \(\ell = \ell(X_0)\) the label, \(H(\cdot)\) the Shannon entropy and \(I(\ell; X_T) = H(\ell) - H(\ell \mid X_T)\) the mutual information between the label and the state --- the bits about the label that the state still carries. Along the chain \(I(\ell; X_T)\) is non-increasing (data processing), and the label is carried exactly if and only if \(I(\ell; X_T) = H(\ell)\) for every \(T\) --- that is, \(\ell\) remains a function of the state (chain rule), and then \(H(X_T) = H(\ell) + H(X_T \mid \ell)\): the committed bits, and the thermal remainder that is free to mix. The two-point mutual information of a Markov chain has the same structure {[}43{]}: for an irreducible aperiodic chain it decays exponentially at a rate set by the second eigenvalue, and for a reducible chain it is a decaying part plus the constant \(H(Z)\), \(Z\) the class label --- the converse Remark, in the mutual-information measure. The leak of Fig. 1b is the decay of \(I(\ell; X_T)\), and the measurement of §4.3 is a lower bound on it, in bits of the committed information.

\hypertarget{what-this-says-about-scaling}{%
\subsection{2.4 What this says about scaling}\label{what-this-says-about-scaling}}

At every level the local rule sets a rate --- \(g\), \(\varepsilon\) (in practice, perplexity), a Lyapunov exponent --- and a structural property sets the class --- the normalization scheme, the Dobrushin coefficient, the conservation law. Improving the rule improves the rate within the class; that is what scaling under a fixed objective does, and why it meets a wall. On a finite system the class is the separation of the two clocks of §1 --- wide enough that, on the horizon of use, what the slow clock carries is conserved --- and an exact conservation law is the limit in which the slow clock stops; a rate that runs both clocks faster, or the fast one alone, leaves the separation where it was. This is an instance of the levels-of-description argument {[}10, 11{]}: the summed loss over a sequence is global in form, but it imposes no conserved quantity at the level of the sequence, and so leaves the growth class of the sequence-level error to the kernel's forgetting --- a property of the trained kernel. The objective's grip on it is through the supremum error, \(|\delta(Q^W) - \delta(P^W)| \le 2W\varepsilon_{\sup}\), which is vacuous at any realistic per-token error (for \(W = 64\) it exceeds \(1\) once \(\varepsilon_{\sup} > 0.008\)), while what the objective lowers is the average (§2.2); the wall at this level is that gap, on the contexts a model generates for itself. Propositions 1--3 and the Remark are the provable part. Where a trained model sits --- whether its own mixing time exceeds the horizon it is used on --- is empirical, expected from compounding error in imitation learning {[}12{]} and the small-exponent argument of {[}1{]}, and measured in §4.3 as the number of windows a commitment survives.

\hypertarget{the-model-as-a-dynamical-system}{%
\section{3. The model as a dynamical system}\label{the-model-as-a-dynamical-system}}

A residual layer updates the state as

\[x_{l+1} = x_l + f_l(x_l), \tag{3}\]

the forward-Euler step of a flow \(\dot x = f(x, t)\) with depth as time {[}39--41, 13, 5{]}, \(x_l\) the residual stream --- the vector per token that is carried from block to block and to which each block adds its output --- after block \(l\), and \(f_l\) what block \(l\) adds to it: one block is one unit step of the flow, and the stream after \(L\) blocks is the input plus the sum of \(L\) writes. The flow supplies the classification of §2.1: over \(L\) layers the state is amplified by up to \(e^{gL}\), by \(O(L)\), or not at all. A finite-depth network lives in the transient of the flow, not at its attractor, so the stability question is how much a perturbation grows over \(L\) steps, and the relevant operator is the propagator rather than the spectrum --- also the conclusion of measurements on trained models {[}6{]}. Fixed points and saddles remain the right objects because they organise the transient: in §4 the lifetimes of metastable states set the depth at which they are still present.

Two structures are needed for a flow to have a phase portrait worth analysing, and they are usually conflated under the one word ``bound.'' A \emph{conserved quantity} \(C(x)\), with \(\nabla C \cdot f = 0\), confines the state to a level set --- a manifold of known dimension --- but gives no convergence; a Hamiltonian flow conserves energy and has no attractor. A \emph{Lyapunov function} \(V(x) \ge 0\) with compact sublevel sets and \(\nabla V \cdot f \le 0\) gives convergence to an invariant set but fixes no manifold. We call the first the \emph{invariant} and the second the \emph{landscape}. A system with neither can escape; one with only the first has a manifold and no landscape; one with only the second has a landscape in a space of unknown extent. Scheme (I) of eq. (2) has the first by construction and, on the evidence of §4.2, the second --- the norm is conserved and the flow on the sphere converges --- which is why it is the one with a phase portrait.

Present architectures normalize, but impose neither kind of bound. Layer normalization {[}37{]} maps a vector to a fixed norm, \(\|\mathrm{LN}(x)\| = \sqrt d\) before its affine map, and the pre-norm (pre-LN) update {[}34{]} is

\[x_{l+1} = x_l + \mathrm{Attn}\big(\mathrm{LN}(x_l)\big) + \mathrm{MLP}\big(\mathrm{LN}(x_l)\big), \tag{4}\]

with \(\mathrm{Attn}\) the attention sublayer and \(\mathrm{MLP}\) the feed-forward sublayer, written in the parallel form of the Pythia models {[}31{]}, which normalize the two reads separately (one \(\mathrm{LN}\) is written for brevity); GPT-2 applies the two sublayers in sequence, each reading its own normalized copy of the stream. In both, each sublayer reads a normalized copy and adds its output to the stream unchanged. The sphere constrains the copy that attention reads; \(x_l\) itself is never normalized and accumulates --- at roughly \(1.045\) per layer in GPT-2 XL by one technical note {[}14{]}, whose favoured explanation is that a normalized sublayer input makes an existing feature hard to cancel and easy to overshadow, so each layer writes slightly larger than the last (we measure \(1.06\)--\(1.15\) on four pre-LN models, §4.3). At initialization, before any such correlation between writes, the expected squared norm of the pre-LN stream grows linearly with depth, between \((1 + l/2)d\) and \((1 + 3l/2)d\), and the post-LN stream's is fixed by its normalization ({[}34{]}, Lemma 2); the trained models grow faster. Normalization is a projection, not a conservation law. The analysis of {[}5{]} instead places the state on the sphere and projects the flow,

\[\dot x_i = P_{x_i}\sum_j A_{ij}(x)\,x_j, \tag{5}\]

which is scheme (I): the projector removes the component of the attention average along \(x_i\), so the token turns and never changes length. Equations (4) and (5) are not the same system: one bounds a copy by projection, the other conserves a quantity along the flow.

Once the object is a flow, the method is standard: fixed points, their Jacobians \(J\), basins, bifurcations. The spectrum of \(J\) is insufficient when \(J\) is non-normal (\(JJ^{\top} \ne J^{\top}J\)): a perturbation can be amplified by a large factor before it decays even when every eigenvalue is stable, and the relevant quantity is the propagator norm \(\max_t \|e^{Jt}\|\). This is the mechanism of transition to turbulence in shear flows with no unstable eigenvalue {[}15{]}; it has been exploited in recurrent networks {[}16, 17{]}; and in transformers, eigenvalue-based predictions of perturbation survival across depth are wrong by seven to eleven orders of magnitude, in their words {[}6{]} and, by per-layer Jacobians, the early layers of the residual stream are strongly non-normal {[}18{]}. Those measurements are descriptive; §4 asks where, in the simplest transformer, the non-normality comes from.

\hypertarget{a-minimal-model}{%
\section{4. A minimal model}\label{a-minimal-model}}

\hypertarget{system}{%
\subsection{4.1 System}\label{system}}

We use the interacting-particle model of {[}5{]}: tokens as points in \(\mathbb{R}^d\), attention weights \(A_{ij}(z) = \mathrm{softmax}_j(\beta\langle z_i, z_j\rangle)\) with \(\beta\) the inverse temperature of eq. (1), the query, key and value maps set to the identity (\(Q = K = V = I\)), no feed-forward block. It is the simplest system that is recognisably a transformer and for which a rigorous analysis exists, and it is meant to showcase the mechanisms of §2--3, not to stand for a trained network: value maps, masks and feed-forward blocks are omitted, and trained networks are measured in §4.3. We run the three flows of eq. (2) with \(n = 32\) tokens, \(d = 3\), \(g = 1\), \(\beta \in [0.25, 9]\), from tokens uniform on the sphere (seed 0), repeat the growth and saddle measurements for \(d \in \{3, 8, 32, 128\}\) at \(n = 32\) and for \(n \in \{64, 128\}\) at \(d \in \{3, 8\}\), and the non-normality of random configurations (Table B1b) at \(n = 32\), and compute the escape eigenvalue of every metastable plateau in twelve further runs (Appendix B). Everything reported is computed; the one analytic result, eq. (6), is checked against the numerics.

\hypertarget{results}{%
\subsection{4.2 Results}\label{results}}

The picture first, then the figures. Under (I) every token sits on the sphere and is pulled toward a weighted average of all tokens, itself included, with weight \(e^{\beta\cos\theta}\): strong toward tokens it already resembles, exponentially weak toward tokens far away. Consensus --- all tokens at one point --- is the attractor. A state with the tokens in a few tight clusters is nearly at rest: each cluster pulls its own members back (fast, at a rate of order \(g\)) and feels the other clusters only through weights of order \(e^{-\beta(1-\cos\theta)}\), so the clusters drift toward one another exponentially slowly in \(\beta\). In a symmetric arrangement --- two equal clusters at opposite poles --- the drift vanishes exactly and the state is a fixed point, stable against everything but a relative rotation of the clusters, which grows: a saddle. That is for the flow of eq. (2), whose value map is the identity; with a symmetric value map that has a simple dominant direction, the two-cluster state aligned with it can be asymptotically stable {[}47{]}, a case not treated here. The flow therefore sorts the tokens into clusters quickly and then leaves the clustered state slowly, at a rate set by the weakest cross-cluster weight --- fast separation, long persistence, and a lifetime that grows exponentially in \(\beta\). That is the two-timescale behaviour the figures show; what \(d\) changes is not this mechanism but which saddle a random start falls toward.

\begin{figure}
\centering
\includegraphics[width=\linewidth,keepaspectratio]{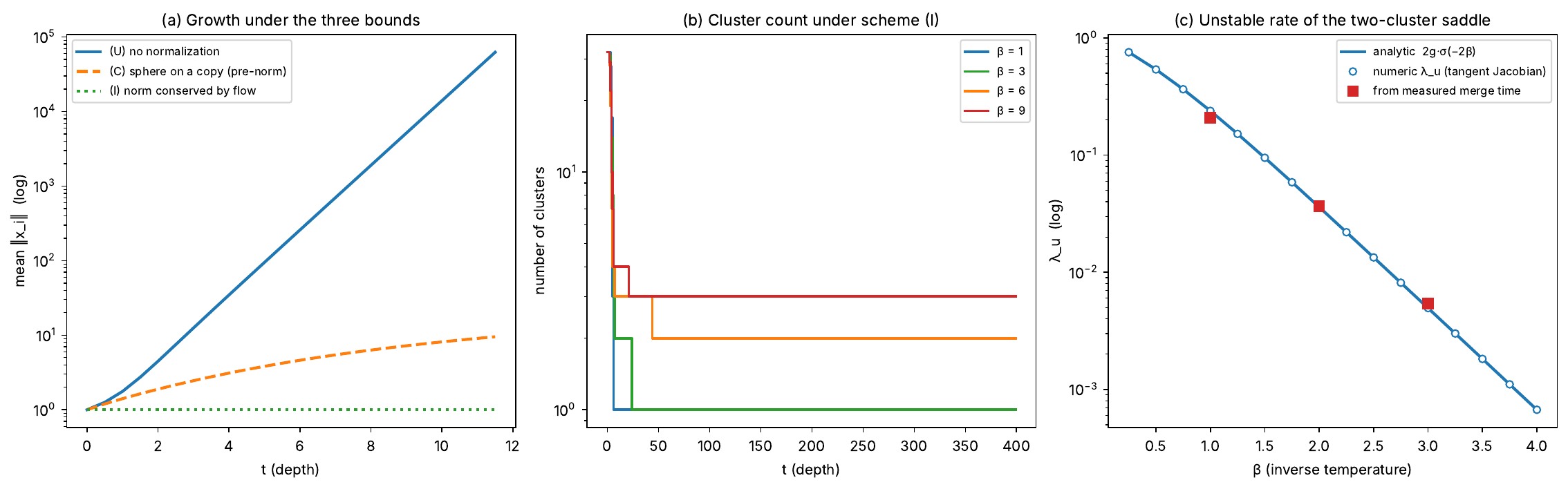}
\caption{\textbf{Fig. 2.} (a) Mean token norm against depth for schemes (U), (C), (I) at \(\beta = 1\), log scale. (b) Number of clusters against depth under (I) for \(\beta = 1, 3, 6, 9\); single run, seed 0 (six-run statistics in Table B2). (c) Unstable rate of the antipodal two-cluster saddle against \(\beta\): eq. (6), the computed tangent-Jacobian eigenvalue, and the rate inferred from measured merge times. From \texttt{toy\_v2.py} (\texttt{outputs/toy\_v2\_output.json}), \texttt{toy\_v2\_fig.py}.}
\end{figure}

\emph{Three bounds, three classes (Fig. 2a).} Under (U) the norm grows exponentially with fitted rate \(0.998 \approx g\); under (C) linearly; under (I) it is \(1.000\) throughout. The mechanism is that of Proposition 1. Attention writes a convex combination of what it reads: under (U) the increment has norm up to \(g\) times the largest token norm, so the largest norm grows in proportion to itself; under (C) what is read is the unit copy, so the increment has norm at most \(g\); under (I) the increment is tangent to the sphere through \(x_i\) and changes no norm. Across the sweep (Table B1a) the (U) rate is \(0.998\)--\(1.000\) everywhere; the (C) slope varies from \(0.52\) to \(0.98\), below the bound \(g\) and approaching it as the tokens align; (I) is \(1.000\) everywhere. The rate inside the linear class moves with \((n, d, \beta)\); the class does not.

\emph{The conserving flow has a phase portrait (Fig. 2b).} At \(\beta = 1\) and \(3\) the tokens reach consensus at \(t \approx 6\) and \(24\). In the seed-0 run of Fig. 2b, at \(\beta = 6\) and \(9\) they collapse within \(t \lesssim 10\) to three or four clusters and then stay at two or three to the end of the run at \(t = 400\) (depth as time): the two-timescale metastability posed in {[}5{]} and proved in {[}48{]}: tokens that start in \(k\) separated caps of height \(\varepsilon\) stay within enlarged caps, of twice the height, for a time at least \((\varepsilon/n)\,e^{(1-\alpha)\beta}\), \(\alpha\) the largest inner product between distinct enlarged caps, so for two opposite clusters the exponent tends to \(2\beta\) as the caps shrink --- the exponent of the lifetime law below; the rate itself and the merge times are not in it. For the causally masked flow with \(V = I\), {[}46{]} prove convergence of almost every start to the first token's position, for any \(Q\), \(K\) and \(\beta\), and note that the collapse is seldom seen numerically because clustered states persist; their proof identifies the antipodal two-cluster state as unstable, with \(d - 1\) positive eigenvalues given by the attention weight between antipodal points. Eq. (6) below is that eigenvalue in closed form for the unmasked flow, with its lifetime law and the measured merge times. Over six initial conditions (Table B2), every \(\beta = 6\) run at \(d = 3\) and \(d = 8\) sits at exactly two clusters at \(t = 400\); at \(d = 32\) and \(128\) all six reach consensus within the run. The attractor itself is degenerate and normal: at consensus the tangent Jacobian has eigenvalue \(-1.000\) with two zero modes (rigid rotations) for \(\beta = 0.5, 2, 8\) alike, non-normality \(0.000\), propagator norm \(1.000\). The attractor of this model is rank-one collapse; the structure is in the slow states on the way to it.

\emph{The saddles carry closed-form structure (Fig. 2c).} For \(n/2\) tokens at \(a\) and \(n/2\) at \(b\) with \(\langle a, b\rangle = \cos\theta\), the flow reduces to \(\dot\theta = -2g\,\sigma\big(-\beta(1-\cos\theta)\big)\sin\theta\), \(\sigma\) the logistic function (Appendix A; the \(n = 2\) case of the equiangular reduction of {[}5, Theorem 6.8{]}, used here beyond its orthogonal start). The chain is short: the weight a token puts on the opposite cluster is \(\sigma(-\beta(1-\cos\theta))\); the pull it exerts vanishes with \(\sin\theta\), so the antipodal configuration is an exact fixed point (the vector field \(F\) of eq. (2) vanishes there to \(\|F\| \sim 10^{-16}\) numerically); and a tilt away from it grows at the rate set by the residual cross-cluster weight \(\sigma(-2\beta)\),

\[\lambda_u(\beta) = 2g\,\sigma(-2\beta) \simeq 2g\,e^{-2\beta} \quad (\beta \gg 1), \tag{6}\]

so the lifetime of the two-cluster state grows as \(e^{2\beta}\) --- the form of an activation law, here from a deterministic eigenvalue rather than a noise-driven crossing. At \(g = 1\), \(2\sigma(-2\beta) = 1 - \tanh\beta\): the identity-value, equal-cluster case of the two-cluster spectrum in {[}47, Lemma 10{]}, stated there for a value map with a simple dominant eigenvalue; the formula holds for the identity (checked numerically; Appendix B). Read eq. (6) as eq. (1) at work: a token at one pole scores \(+\beta\) on its own cluster and \(-\beta\) on the opposite one, a gap of \(2\beta\) in the exponent, so \(\sigma(-2\beta)\) is the Boltzmann weight it puts on the far cluster, and the escape rate is the gain times that weight.

\emph{The two clocks in closed form.} These are the two clocks of §2.4. Within a cluster a token relaxes at a rate of order \(g\) (the consensus eigenvalue is \(-g\)); across the gap the clusters escape at \(\lambda_u = 2g\,\sigma(-2\beta)\); the ratio of the two, \(1/[2\sigma(-2\beta)]\), does not contain \(g\). The gain runs both clocks faster and leaves their separation alone; \(\beta\) sets it, through the exponential in the softmax weight, and the class appears as \(\beta\) grows: the ratio is \(4\) at \(\beta = 1\), where the clusters merge at \(t = 22\) against relaxation in a time of order one, \(2\times10^{2}\) at \(\beta = 3\), \(8\times10^{4}\) at \(\beta = 6\) and \(3\times10^{7}\) at \(\beta = 9\), where the plateaus outlive the run.

\emph{Checks of eq. (6) (Fig. 2c; Table B1a).} The computed eigenvalue matches (6) to four significant digits at every \(\beta\) from \(0.5\) to \(4\), every \(d\) from \(3\) to \(128\) and every \(n\) from \(32\) to \(128\) (ratio \(1.0000\)--\(1.0003\), Table B1a; to six digits at \(d = 3\)); the unstable subspace has dimension \(d - 1\), the relative rotations of the two clusters. From an initial tilt \(\varphi_0 = 10^{-2}\) radians the measured merge times are \(22\), \(126\) and \(855\) at \(\beta = 1, 2, 3\), against \(19\), \(128\) and \(931\) from \(\lambda_u^{-1}\ln(1/\varphi_0)\); at \(\beta = 4\) the predicted \(6.9 \times 10^3\) exceeds the window and no merge is seen.

\emph{How far the saddle law holds.} Eq. (6) describes the motion only near the antipode: for a tilt \(\varphi = \pi - \theta\) the closing speed of the reduction is \(2g\,\sigma(-2\beta)\,e^{\beta\varphi^2/2}\,\varphi\) to leading order at large \(\beta\), so the saddle's rate holds for \(\varphi\) well below \(\sqrt{2/\beta}\) --- \(33°\) at \(\beta = 6\), \(27°\) at \(\beta = 9\); the exact speed is within \(15\%\) of the saddle law out to \(10°\) and \(2\)--\(3\) times it at \(30°\) --- and beyond that the clusters drift at the local cross-cluster weight (Appendix B).

\emph{The plateaus of the flow are drift (Fig. 2b; Table B4).} Every plateau the flow visits has an unstable direction: all \(30\) plateaus observed in twelve further runs at \(\beta = 6\) and \(9\) --- two to six clusters --- have a positive largest eigenvalue \(\lambda_{\max}\) of the tangent Jacobian at their midpoint; the \(17\) that ended within the run after more than five units lasted \(2.3\)--\(5.0\) times \(\lambda_{\max}^{-1}\) (one five-unit interval, at the detection threshold, ended at \(0.1\)), and those that did not end had not yet reached one. These states are not at rest near a fixed point: the pair of clusters that merges at the end of a plateau starts it at \(55°\)--\(107°\), far from the antipode, and drifts together under the two-cluster equation of Appendix A with the cluster sizes put in, and the plateau length is that drift time --- ratio \(1.03\)--\(1.76\), median \(1.10\), over the \(18\) plateaus that ended, the merging pair being the one the equation predicts in all \(18\) (Appendix B; the general statement is the subject of a separate note, in preparation). The two-cluster plateaus, which sit short of the antipode with unequal clusters, escape \(1.4\)--\(29\times\) faster than eq. (6), approaching it as the angle approaches \(180°\) --- eq. (6) is the floor. The metastable lifetimes of Fig. 2b are drift times under the exponentially weak cross-cluster weight, and at the antipodal fixed point, where the drift vanishes, the lifetime is set by the unstable eigenvalue, a closed-form function of \(\beta\).

\begin{figure}
\centering
\includegraphics[width=\linewidth,keepaspectratio]{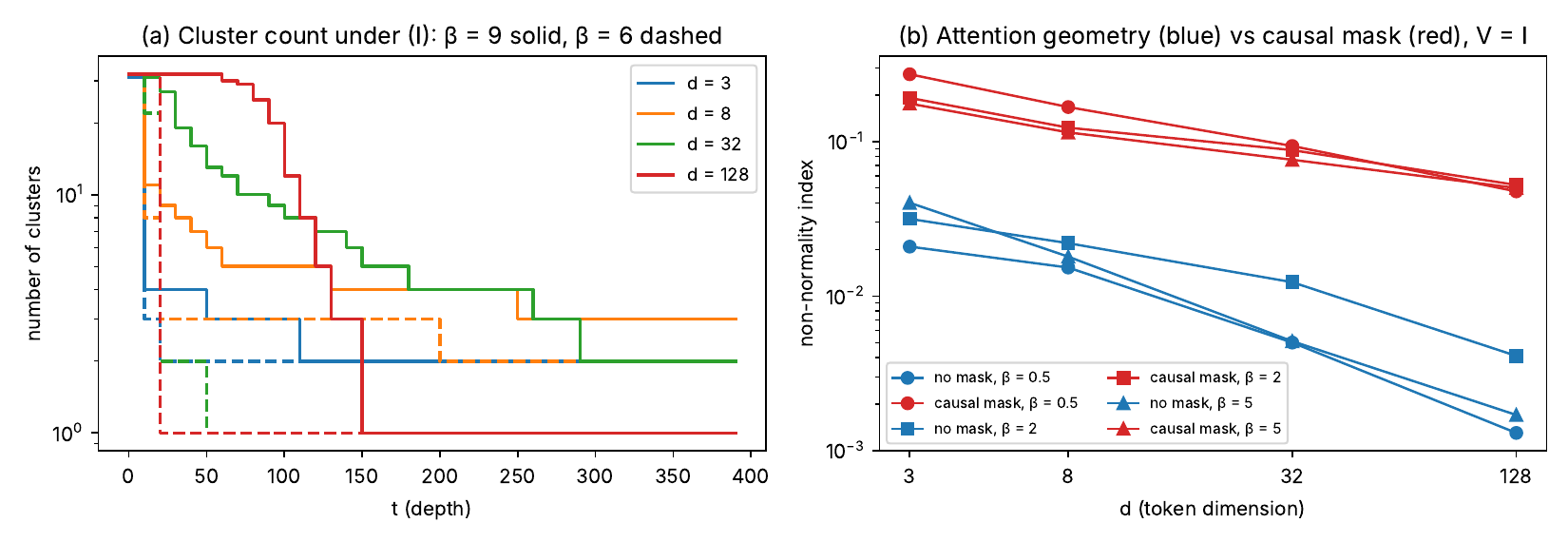}
\caption{\textbf{Fig. 3.} Dimension dependence. (a) Cluster count against depth under (I) for \(d = 3, 8, 32, 128\) at \(\beta = 9\) (solid) and \(\beta = 6\) (dashed); single run per cell, seed 11; six-run statistics in Table B2. (b) Non-normality index of the tangent Jacobian at random configurations with \(V = I\), without mask (blue) and with the causal mask (red), for \(\beta = 0.5, 2, 5\), against \(d\). From \texttt{toy\_v2\_dsweep.py}, \texttt{toy\_v2\_dsweep\_fig.py}.}
\end{figure}

\emph{Which plateaus are visited depends on \(d\) (Fig. 3a, Table B2).} The rate law (6) is dimension-independent; the states the flow passes through are not. At \(d = 3\) and \(8\), few-cluster states persist to the end of the window at \(\beta \ge 6\). At \(d = 128\) random tokens are nearly orthogonal (mean \(|\cos| = 0.07\) against \(0.51\) at \(d = 3\)), so each token attends mostly to itself (\(A_{ii} = 0.995\) at \(\beta = 9\)) and the metastable state is the fully dispersed one: all six runs hold \(31\)--\(32\) clusters to \(t \approx 50\), then collapse to consensus at \(t = 140\)--\(226\) without lingering at few-cluster states. The invariant and the rate law are the same at every \(d\); the landscape the flow explores is not.

\emph{The bounded flow is nearly a gradient system; non-normality enters with the value map and the mask (Table 1).} At both fixed points the tangent Jacobian is symmetric --- analytically at consensus (Appendix A), to finite-difference precision at the saddle. Away from them we measured the non-normality index \(\|J J^{\top} - J^{\top} J\|_F / \|J\|_F^2\), \(\|\cdot\|_F\) the Frobenius norm --- the scaled commutator norm, one standard measure of non-normality (zero for a normal \(J\)) --- at \(N = 12\) metastable plateau states and \(N = 12\) random configurations, under four conditions: the idealised flow (\(V = I\), no mask); a random value map \(V = I + 0.5\,\xi\), \(\xi\) a \(d \times d\) matrix of independent standard normal entries; a causal mask; both. At plateau states the idealised flow and the masked flow do not overlap over samples (idealised maximum \(0.0125\), mask minimum \(0.042\)). Across the dimension sweep (Fig. 3b, Table B1b) the attention geometry's own index at random configurations falls from \(0.02\)--\(0.04\) at \(d = 3\) to \(0.001\)--\(0.004\) at \(d = 128\), while the mask's contribution stays \(4\)--\(13\) times above it at \(d = 3\) and \(13\)--\(37\) times at \(d = 128\) (Table B1b). The mechanism is the symmetry of the kernel: with \(Q = K\) the score \(\langle x_i, x_j\rangle\) is symmetric and the flow is close to a gradient flow; the causal mask removes half of the kernel, and a value map rotates what is written relative to what is read. Of the two, {[}6{]} retains the mask (its propagator is the causal attention pattern) and excludes the value map together with normalization. The finding does not carry over to a trained network: in GPT-2 the learned attention pattern alone is strongly non-normal (§4.3), presumably because a learned \(W_Q \ne W_K\) makes the kernel asymmetric on its own; we did not test a \(W_Q = W_K\) control.

\begin{longtable}[]{@{}
  >{\raggedright\arraybackslash}p{(\columnwidth - 10\tabcolsep) * \real{0.1667}}
  >{\raggedright\arraybackslash}p{(\columnwidth - 10\tabcolsep) * \real{0.1667}}
  >{\raggedright\arraybackslash}p{(\columnwidth - 10\tabcolsep) * \real{0.1667}}
  >{\raggedright\arraybackslash}p{(\columnwidth - 10\tabcolsep) * \real{0.1667}}
  >{\raggedright\arraybackslash}p{(\columnwidth - 10\tabcolsep) * \real{0.1667}}
  >{\raggedright\arraybackslash}p{(\columnwidth - 10\tabcolsep) * \real{0.1667}}@{}}
\toprule\noalign{}
\begin{minipage}[b]{\linewidth}\raggedright
configuration
\end{minipage} & \begin{minipage}[b]{\linewidth}\raggedright
\(\beta\)
\end{minipage} & \begin{minipage}[b]{\linewidth}\raggedright
\(V=I\), no mask
\end{minipage} & \begin{minipage}[b]{\linewidth}\raggedright
\(V\) random, no mask
\end{minipage} & \begin{minipage}[b]{\linewidth}\raggedright
\(V=I\), mask
\end{minipage} & \begin{minipage}[b]{\linewidth}\raggedright
\(V\) random, mask
\end{minipage} \\
\midrule\noalign{}
\endhead
\bottomrule\noalign{}
\endlastfoot
plateau & 0.5 & 0.0079 ± 0.0033 & 0.104 ± 0.064 & 0.158 ± 0.058 & 0.177 ± 0.089 \\
plateau & 2 & 0.004 ± 0.002 & 0.057 ± 0.036 & 0.070 ± 0.016 & 0.126 ± 0.047 \\
plateau & 5 & 0.0006 ± 0.001 & 0.043 ± 0.033 & 0.055 ± 0.008 & 0.101 ± 0.060 \\
random & 0.5 & 0.020 ± 0.005 & 0.204 ± 0.125 & 0.252 ± 0.029 & 0.269 ± 0.074 \\
random & 2 & 0.032 ± 0.006 & 0.149 ± 0.045 & 0.193 ± 0.014 & 0.173 ± 0.034 \\
random & 5 & 0.043 ± 0.007 & 0.149 ± 0.041 & 0.183 ± 0.012 & 0.150 ± 0.032 \\
\end{longtable}

\emph{Table 1. Non-normality index of the tangent-space Jacobian, mean ± s.d. over \(N = 12\) samples per cell; \(n = 32\), \(d = 3\). Plateau states are configurations reached by the (I) flow at \(\beta = 9\) after \(t = 60\) from fresh random starts; the Jacobian is then evaluated at the \(\beta\) of the row at that configuration, which is a plateau of the \(\beta = 9\) flow only; down the plateau column the \(\beta\)-dependence is that of the Jacobian at one fixed clustered configuration, not of a plateau found at each \(\beta\). From \texttt{toy\_v2\_runs.py}.}

\emph{Robustness: the invariant bounds the state, the landscape decides the readout (Table B3).} A \(10^{-3}\) perturbation of the initial tokens, integrated to \(t = 12\), is amplified in the state by \(2 \times 10^{5}\)--\(7 \times 10^{6}\) under (U), by \(8\)--\(18\) under (C) and by \(0.8\)--\(8\) under (I) across \(\beta = 1, 5\) --- at \(\beta = 1\) the (U) figure is the carrier's own growth, \(e^{gt} = 1.6 \times 10^{5}\) against a final norm of \(4 \times 10^{4}\), so relative to the stream it is about \(5\); at \(\beta = 5\) it is \(1.2 \times 10^{2}\) relative to the stream, a sensitivity in its own right. The \emph{angular} deviation, what a readout through normalization sees, is not ordered the same way: at \(\beta = 1\) the three schemes are within a factor of three, and at \(\beta = 5\) (I) is not the most robust of the three in angle: its maximum (\(47\)) is eighteen times that of (C) and within a factor of \(1.3\) of that of (U) (\(61\)), because the bounded flow passes through the slow states of §4.2, whose unstable directions (Table B4) amplify angular perturbations --- the invariant/landscape distinction of §3, measured.

\emph{What the model shows.} The growth class is set by the kind of bound; only the conserved bound yields a phase portrait; and the analysis then delivers closed-form, checkable results. Three things were not anticipated: the invariant that makes the object well-posed makes its attractor trivial; the non-normality is introduced here by the value map and the mask rather than by the attention geometry; and a conserved norm bounds the state but not the readout. All three say that \emph{which} invariant and \emph{which} landscape are imposed decide whether the result is collapse, structure or sensitivity.

\hypertarget{measurements-on-trained-models}{%
\subsection{4.3 Measurements on trained models}\label{measurements-on-trained-models}}

We tested the paper's claims on trained models under pre-registered rules: templates, thresholds and metrics were fixed and committed before each run, and every number below traces to a result file in the repository (Appendix C). The models are GPT-2 small and XL {[}30{]}, the Pythia suite at 160m, 410m, 1b and 1.4b {[}31{]} --- same data, same order, same architecture, only size differs --- and GPT-1 as distributed {[}32{]}, whose residual stream is renormalized after every block (post-LN), the contrast to the pre-LN others. Five experiments, two controls (decoder, window length) and two extra arms of the own-dynamics test (size, ambiguity), grouped as depth, position and the hypothesis test; four experiments and both controls carry pre-registered rules, each reported as met or not, and the fifth experiment (the non-normality decomposition) carried three registered predictions, of which the first fails at every layer measured (C.3). Table 2 lists the registered rules and predictions that bear on a claim, with their outcomes and the reading given to each; the sanity rules, control bands and registered expectations are in Table C0 of Appendix C, which also maps every block of the appendix to the paragraph that rests on it.

\emph{Table 2. The pre-registered rules and predictions that bear on a claim, with outcome, the reading registered, and the reading given here. The sanity rules --- label recovery in context (Exp 1, R3: met, 0.96) and the surface-at-chance rule of the own-dynamics runs (R3′: met, 16/16) --- are reported with their outcomes in Table C0 of Appendix C.}

\begin{longtable}[]{@{}
  >{\raggedright\arraybackslash}p{(\columnwidth - 8\tabcolsep) * \real{0.1111}}
  >{\raggedright\arraybackslash}p{(\columnwidth - 8\tabcolsep) * \real{0.2778}}
  >{\raggedright\arraybackslash}p{(\columnwidth - 8\tabcolsep) * \real{0.2222}}
  >{\raggedright\arraybackslash}p{(\columnwidth - 8\tabcolsep) * \real{0.1852}}
  >{\raggedright\arraybackslash}p{(\columnwidth - 8\tabcolsep) * \real{0.2037}}@{}}
\toprule\noalign{}
\begin{minipage}[b]{\linewidth}\raggedright
experiment
\end{minipage} & \begin{minipage}[b]{\linewidth}\raggedright
rule (registered)
\end{minipage} & \begin{minipage}[b]{\linewidth}\raggedright
outcome
\end{minipage} & \begin{minipage}[b]{\linewidth}\raggedright
registered reading
\end{minipage} & \begin{minipage}[b]{\linewidth}\raggedright
reading given
\end{minipage} \\
\midrule\noalign{}
\endhead
\bottomrule\noalign{}
\endlastfoot
Exp 1 (fixed text) & R1: commitment trace ≥ 3× surface at \(T = 256\); R2: commitment slope \textgreater{} −0.2, with surface slope \textless{} −0.5 or surface within 2× of the floor & not met, 3/3 models (ratios 0.40--0.82; commitment slopes −0.54 to −0.57; the surface clause met, slopes −0.54 to −0.58) & a commitment leaves a larger, slower trace than a change of wording & the fixed-text state does not single out a commitment; influence, not accumulated error \\
Exp 2 (norm growth) & one rule: pre-LN ratio ≥ 1.02 and post-LN ratio within {[}0.99, 1.01{]} & not met as registered: pre-LN half met, 4/4 (1.057--1.149); post-LN half missed by 0.0005 (0.9895) & the stream grows under pre-LN and not under post-LN & as registered in substance --- no monotone trend in post-LN, the band missed by a fortieth of its width; the curve alone does not fix the class \\
Exp 3 (non-normality) & predictions, no decision rule --- P1: pattern-only, no-mask lowest; P2: mask raises; P3: value/output (OV) maps raise & P1 no at every layer; P2, P3 mixed & the toy's decomposition carries over & it does not: the learned pattern is non-normal on its own \\
Exp 4 (depth perturbation) & every pre-LN \(a_N\) (deviation norm at the last block, relative to the perturbation) ≥ 3× post-LN & met (5.6--27×, one post-LN model) & the bound governs the state & as registered, with the carrier-growth reading added \\
Exp 4 & angular spread \textless{} 3 over four models & not met (5.1; 11.4 over five) & angular robustness is not ordered by the bound & the bound does not set it; the registered statistic failed \\
Exp 1′ (own dynamics; GPT-2, Pythia 160m--1.4b) & R1′: commitment − surface accuracy ≥ 0.15 at every \(k \ge 1\); R2′: commitment accuracy ≥ 0.65 at \(k = 10\) & not met, 5/5 models & the hypothesis holds in present models & not supported; the measurement is the baseline \\
Controls: Exp 1″ (decoder), Exp 1‴ (window) & nucleus within ±0.10 of pure at every \(k\); \(W = 256\) within ±0.10 of \(W = 64\) per hop; R1′ and R2′ still failing & met (max 0.10; max 0.08) & the loss is the dynamics, not the sampler; the per-hop leak is independent of \(W\) & as registered \\
Exp 1⁗ (own dynamics; OLMo-2 1B, Qwen2.5-1.5B) & P1--P5: in-window ≥ 0.90; interval at \(k = 5, 10\) contains 0.5 and ends below 0.65; one-hop value in {[}0.50, 0.75{]}; R3′; nucleus within ±0.10 of pure --- with R1′ and R2′ & P1--P5 met, 2/2 models; R1′ and R2′ not met, 4/4 runs & the class result holds on current architectures & as registered; the one-hop value is higher (0.65--0.69) and in one model part of it is not restatement \\
\end{longtable}

\begin{figure}
\centering
\includegraphics[width=\linewidth,keepaspectratio]{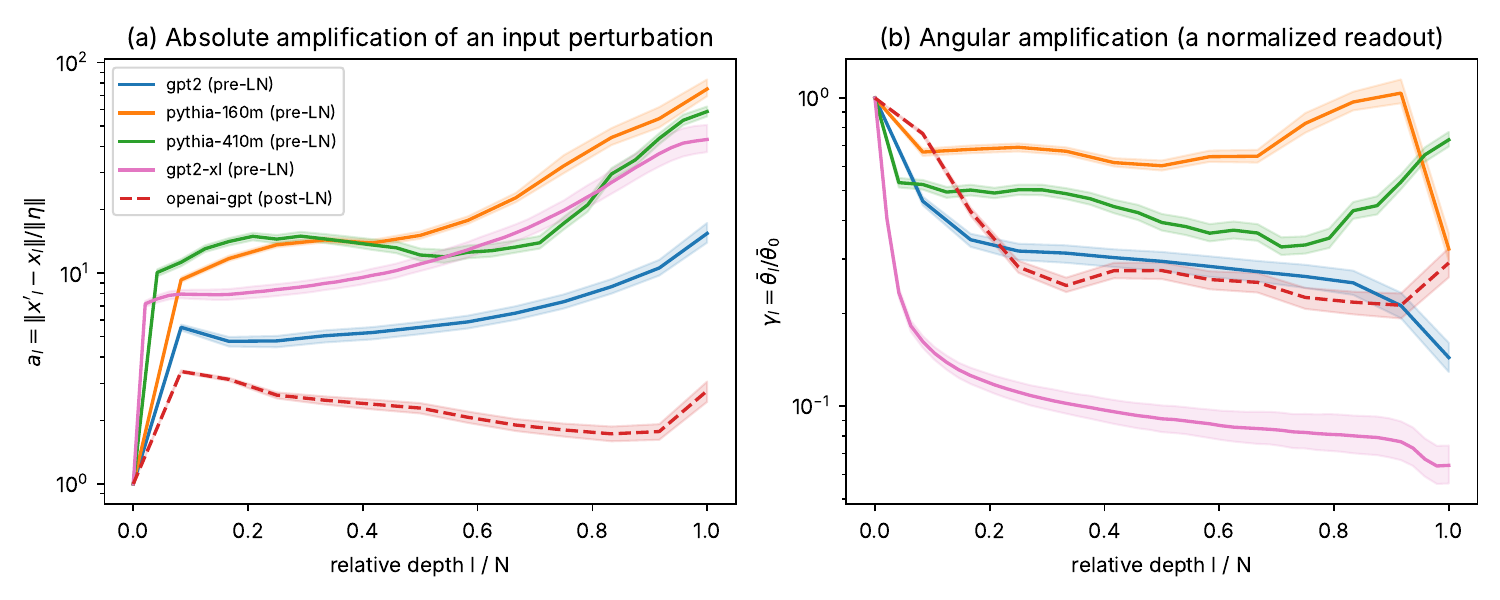}
\caption{\textbf{Fig. 4.} Depth. (a) Absolute amplification \(a_l\) of a \(10^{-3}\) input perturbation against relative depth, median and interquartile range over 1,000 draws; pre-LN solid, post-LN dashed. (b) Angular amplification \(\gamma_l\), the deviation a normalized readout sees. From \texttt{fig4\_trained\_models.py}.}
\end{figure}

\begin{figure}
\centering
\includegraphics[width=\linewidth,keepaspectratio]{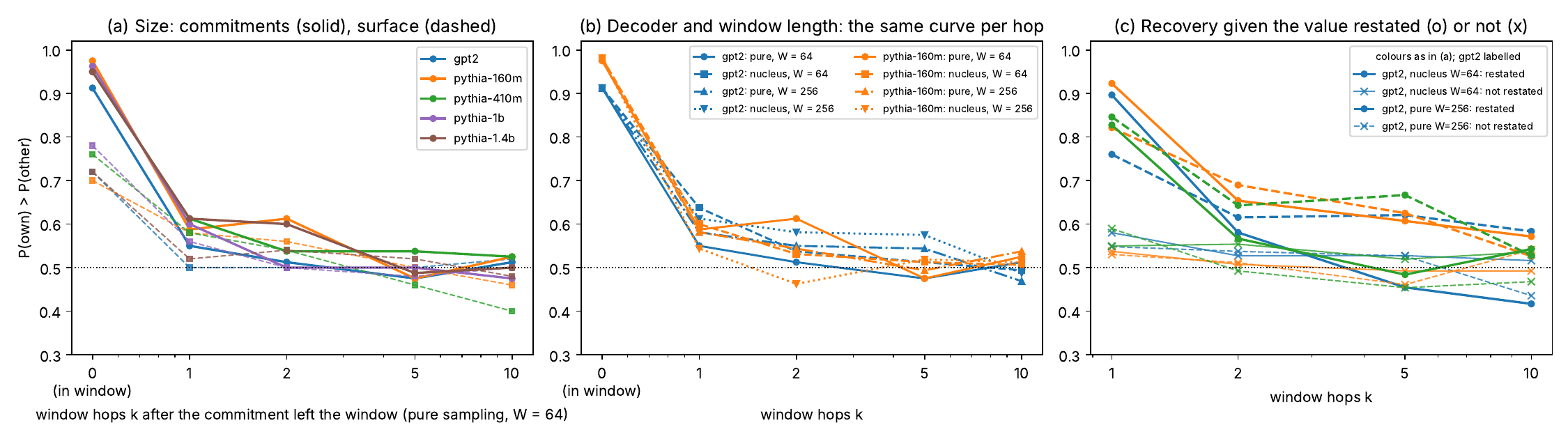}
\caption{\textbf{Fig. 5.} The hypothesis test on trained models. (a) Label recovery \(P(\text{own}) > P(\text{other})\) against window hops \(k\) after the commitment left a 64-token window, the model generating its own continuation by pure sampling; commitments solid, surface dashed, five models, chance 0.5; \(k = 0\) is the prefix still in the window. (b) The same for GPT-2 and Pythia-160m under pure and nucleus sampling and at \(W = 64\) and \(256\), overlaid. (c) Recovery of commitments given that the model has restated the value by hop \(k\) (circles) or has not (crosses), three models, nucleus \(W = 64\) (solid) and pure \(W = 256\) (dashed). From \texttt{fig4\_trained\_models.py} on the result files of Appendix C.}
\end{figure}

\emph{Depth: the bound governs the state, not the readout (Fig. 4).} A perturbation \(\eta\) of the block-0 input, \(\|\eta\| = 10^{-3}\) of the mean token norm, was followed through the residual stream of a network of \(N\) blocks: \(a_l\) is the norm of the deviation after block \(l\) relative to \(\|\eta\|\), and \(\gamma_l\) the mean angle between perturbed and unperturbed token vectors relative to its value at the input. Without a norm bound the state carries it 15--75-fold by the last block; renormalized after every block, 2.8-fold. The pre-registered rule --- every pre-LN model at least \(3\times\) the post-LN one --- is met, at \(5.6\)--\(27\times\). This is the stream's own growth, not a sensitivity: from the block-0 input the pre-LN streams grow \(74\)--\(566\)-fold in norm and the post-LN stream \(8\)-fold, so relative to the stream the deviation shrinks in every model, to \(0.08\)--\(0.8\) of its value at the input; measured from after the first block, which multiplies the embedding norm by \(4\)--\(17\), it shrinks in four models and grows by \(1.4\) in Pythia 410m (C.7) --- a measurement consistent with Proposition 1's bound on the state, with the perturbation as a tracer. The chain is that of eq. (4): a pre-LN block reads a normalized copy and writes into a stream that is never rescaled, so what each block adds to the deviation stays; a post-LN block renormalizes the stream after every write. The angular deviation is not ordered by the bound: across the four models the rule was set on (GPT-2 small, Pythia 160m and 410m, GPT-1) it spans a factor \(5.1\), with GPT-2 small the most robust and post-LN GPT-1 second; over all five it spans \(11.4\), and the most robust is the largest pre-LN model, GPT-2 XL. The rule we set for this, a spread below \(3\times\), is therefore not met: angular robustness varies by an order of magnitude among the pre-LN models themselves, which says that the state bound is not what sets it, by a different reading than the one registered. In every model the angle has \emph{contracted} by the last block (\(\gamma_N < 1\)), though not monotonically: in the two Pythia models it grows again over the last third of the network --- Pythia 160m from \(0.60\) at layer 6 to \(1.04\) at layer 11, the one interior crossing of \(1\), before the final block takes it to \(0.32\); Pythia 410m from \(0.33\) to \(0.73\) over the last seven layers --- while the norm grows: \(1.06\)--\(1.15\) per layer in the pre-LN models, GPT-2 XL at \(1.059\) against the \(1.045\) of {[}14{]}, with no monotone trend in post-LN GPT-1 (fitted ratio \(0.9895\), missing the pre-registered band \([0.99, 1.01]\) by \(0.0005\); median raw ratio \(1.007\)). A fitted ratio above one is not the exponential class of eq. (2). Under a normalized read the write cannot see the state's norm, so a pre-LN block is in class (C) by construction, with a layer-dependent gain, and the increments (each a lower bound on the write's norm) rise with depth --- in GPT-2 small from \(5.6\) at block 2 to \(70\) at block 11 and \(256\) at the last; as a fraction of the norm entering the block, from \(0.08\) at blocks 3--5 to \(1.1\) at the last (C.7) --- which an exponential fit absorbs: later blocks write bigger. The profile is exponential in form: an exponential fit beats a linear one by the Akaike criterion in all four pre-LN models (by \(4\) to \(128\) units; the two are indistinguishable in GPT-1), and in GPT-2 XL the raw per-layer ratio sits at \(1.04\)--\(1.09\) over layers 7 to 44. What training has arranged is therefore a write that grows with depth in step with a stream it cannot see. The growth curve by itself cannot tell (U) from (C) once the gain varies with depth; the class is assigned by construction here, not measured. The toy's decomposition of non-normality (Table 1) does not carry over: in GPT-2 the attention pattern alone, without mask or value map, has index \(0.10\)--\(0.41\) at layers 1, 6 and 11 and is never the lowest of the four conditions (one context, descriptive; C.3). Two limits: with one post-LN model, attributing the small state response to LayerNorm placement is a comparison, not a controlled experiment; and the direction's robustness is set by something other than the norm bound that the measurement does not identify --- the landscape is observed by its effect, not named.

\emph{Position: influence mixes algebraically (Fig. C1; C.1).} For two contexts differing in one early token and followed by the same fixed text, the total-variation distance between next-token distributions decays as \(T^{-0.56 \pm 0.02}\) over \(T \in [8, 256]\), for a commitment and for a surface change alike, in three models: consistent with a power law over that range, the same for every kind of early difference. Its pre-registered rules --- a commitment's trace \(3\times\) a surface change's at \(T = 256\), and a commitment slope above \(-0.2\) --- fail in all three models (ratios \(0.40\)--\(0.82\); commitment slopes \(-0.54\) to \(-0.57\); C.1): the fixed-text state does not single out a commitment from a change of wording. It is an influence measurement --- the sensitivity of a fixed text to its opening --- not the accumulated error of §2.2 and not the model's own dynamics, which the hypothesis test measures.

\emph{The hypothesis: a commitment does not survive the model's own dynamics (Fig. 5a).} Each model generated its own continuation by pure sampling with a 64-token sliding window --- one window-hop is \(W = 64\) generated tokens, after which the context is the last \(W\) tokens --- and the probe was applied \(k\) window-hops after the commitment left the window: a probe line asks for the committed value, and the trajectory counts as recovered when the model gives its own value a higher probability than the alternative, so chance is \(0.5\) by construction. In the window, commitments are recovered at \(0.91\)--\(0.98\) (surface --- a template that changes wording and commits to nothing --- at \(0.70\)--\(0.78\): in-window recovery is copying). One hop later: \(0.55\)--\(0.61\); \(0.50\)--\(0.61\) at \(k = 2\); \(0.48\)--\(0.54\) at \(k = 5\) and \(0.48\)--\(0.53\) at \(k = 10\), in all five models. With \(80\) trajectories per cell the standard error per model, at chance, is \(0.06\): the one-hop trace is \(0.9\)--\(2.0\) standard errors above chance per model and, pooled over the five (\(0.59\), \(n = 400\)), \(3.7\) with trajectories counted as independent or \(3.1\) with the eight templates as the units (\(p \approx 0.02\) on seven degrees of freedom; six of the eight above chance; C.4), and from \(k = 5\) every cell is within one standard error of chance (C.4). In the quantity of §2.3, \(I(\ell; X_T)\), Fano's inequality turns the accuracies into a lower bound on \(I(\ell; X_k)\), \(X_k\) the window after \(k\) hops: of one committed bit the probe reads at least \(0.57\)--\(0.83\) in the window, \(0.025\) one hop later (pooled), and nothing distinguishable from zero from \(k = 5\) --- a bound on what the dynamics leaves readable, not on every trace. Scaling from 160m to 1.4b does not change the curve within the resolution of the test, \(\pm 0.06\) per point. The reading registered for this arm was descriptive, with no met/not-met rule: the level at \(k = 1\) was expected to rise with size and the slope of the decay not to change. The level does not rise --- \(0.09\)--\(0.11\) above chance at every size --- and the slopes, fitted on two to four points near chance, spread by \(0.44\), outside the \(\pm 0.3\) the reading anticipated (C.4). Since the measurement saturates at chance, it constrains the class and not the rate. The dynamics under test are the window chain of §2.2 --- the model has no state outside the window --- so a slow clock on the value could only show as the value re-encoded in the model's own text across hops, and that is what the pre-registered rules test: R1′, a \(0.15\) gap over surface at every \(k\); R2′, \(0.65\) at \(k = 10\) (C.4). A model that kept restating what it had committed to --- in about a third of its windows ten hops out --- would pass them; none does. The chain the numbers trace: in the window, attention copies the commitment; the window slides; the generated text rarely re-encodes the value --- the own value is re-mentioned in \(11\)--\(17\%\) of trajectories by \(k = 10\), the other in \(3\)--\(6\%\) --- and the probe, which reads only the window, falls to chance. The label is dropped, not flipped. Under ambiguity (descriptive): a model that mentions a sense at all commits to it fully; with an unresolved pronoun it stays a mixture; given a disambiguated text it keeps the reading of version A in \(65\)--\(87\%\) of trajectories and of version B in \(24\)--\(55\%\), pooled over lexical and referential templates; on the referential templates, where A is the first-mentioned name, \(67\)--\(93\%\) against \(13\)--\(53\%\) --- whether that asymmetry is position or prior is not separated here.

\emph{Decoding control (Fig. 5b; Fig. C2).} Pure sampling lets a small model drift off its subject, so the procedure was repeated with nucleus sampling {[}35{]} (each token drawn only from the most probable tokens whose probabilities sum to \(p = 0.9\); GPT-2, Pythia 160m and 410m, \(160\) trajectories per cell) and at temperature \(0.7\), under a reading fixed in advance: if the nucleus curve lies within \(\pm 0.10\) of the pure one at every \(k \ge 1\) and the rules still fail, the loss is the dynamics and not the sampler (a truncated sampler removes transitions and so lies outside the single-closed-class argument of §2.2; the control is empirical). It does and they do: the largest gap is \(0.10\) (GPT-2 at \(k = 5\), the edge of the band; \(0.05\) in the other two); the registered expectation that nucleus and low-temperature sampling loop more often than pure sampling holds for temperature \(0.7\) (\(47\) and \(93\) of \(160\) trajectories against \(0\)--\(1\) of \(80\) under pure sampling) and only marginally for nucleus (\(2\)--\(7\) of \(160\)); R1′ and R2′ fail in all five runs (commitment at \(k = 10\): \(0.49\)--\(0.54\), every 95 \% Wilson confidence interval within \([0.41, 0.62]\)); and nucleus sampling holds the subject \emph{better} than pure --- a prefix content word is still in the window in \(36\)--\(42\%\) of trajectories at \(k = 1\) against \(25\)--\(34\%\) --- while losing the value at the same rate. Temperature \(0.7\) holds the subject longest (\(54\)--\(68\%\)), recovers no more at \(k = 10\) (\(0.53\)--\(0.54\)), and loops in \(29\)--\(58\%\) of trajectories. Conditioning on what the model wrote (Fig. 5c; descriptive, C.5) locates the one-hop trace: when the model has restated the value by \(k = 1\) --- \(16\)--\(18\%\) of trajectories --- the probe recovers it at \(0.83\)--\(0.92\); when it has not, \(0.54\)--\(0.58\), on or off the subject (\(0.56 \pm 0.05\) and \(0.55 \pm 0.03\), pooled). The trace is mostly the model's own restatement read back by copying; the not-restated pool stays \(0.05\) above chance (\(0.556\), \(n = 396\), \(2.2\) standard errors).

\emph{Window length (Fig. 5b; Fig. C3).} The horizon is counted in window lengths so that the mechanism is stated without reference to \(W\); whether the per-hop leak itself depends on \(W\) was then measured at \(W = 256\) --- four times the window, the same three models, pure and nucleus sampling, \(160\) trajectories per cell --- under a reading fixed in advance: within \(\pm 0.10\) of the \(W = 64\) curve at every \(k \ge 1\) with the rules still failing means the per-hop leak is independent of the window length over this range. It is: the largest difference is \(0.08\) under pure sampling (per-model maxima \(0.08\), \(0.05\), \(0.06\) over all \(k\)), R1′ and R2′ fail in all six runs (commitment at \(k = 10\): \(0.47\)--\(0.54\)), and the restatement split is the same --- restated by \(k = 1\), \(0.76\)--\(0.85\) under pure and \(0.69\)--\(0.80\) under nucleus sampling; not restated, \(0.50\)--\(0.59\) (\(0.81 \pm 0.04\) against \(0.56 \pm 0.03\) pooled, pure). Under nucleus sampling one difference from \(W = 64\) reaches \(0.12\) (Pythia 160m, \(k = 2\), \(1.6\) standard errors); no band was set for that arm. In tokens, the longer window delays the loss by its length --- one hop is \(256\) tokens instead of \(64\) --- and the curve per hop is unchanged within the band. Over the four arms --- pure and nucleus sampling at \(W = 64\) and \(256\) --- in-window recovery spans \(0.91\)--\(0.98\) and one-hop recovery \(0.54\)--\(0.64\). A longer window moves the hop at which the label is lost; it does not change the leak.

\emph{Model families (Fig. 6).} The five models above are of two families and one generation. The procedure was repeated, unchanged, on one model from each of two current families, OLMo-2 1B {[}50{]} and Qwen2.5-1.5B {[}51{]} --- a different normalization and activation, grouped-query attention in Qwen2.5, and for Qwen2.5 a pretraining corpus of \(18\) trillion tokens {[}51{]} --- under pure and nucleus sampling, with five predictions registered before the runs (C.10). All five are met in both models, and R1′ and R2′ fail and R3′ holds, as before. Commitment recovery is \(0.99\) and \(0.97\) in the window, \(0.65\) and \(0.69\) one hop later, and at chance from \(k = 5\): \(0.49\) and \(0.54\) at \(k = 10\), with every 95 \% interval at \(k = 5\) and \(10\) within \([0.41, 0.65]\) under either decoder. The outcome registered as the one that would change this paper --- \(0.65\) at \(k = 10\) in a current model --- did not occur. The one-hop value is higher than in the five earlier models (\(0.55\)--\(0.61\)): the rate is better and the class is the same.

\emph{One family keeps a trace that is not restatement.} In OLMo-2, as in the earlier models, the one-hop value is restatement: \(0.93\) where the value has been restated, \(0.55\) where it has not. In Qwen2.5 the probe still recovers a value that has not been restated, at \(0.63\) one hop on and \(0.60\) at two (95 \% intervals \([0.55, 0.71]\) and \([0.52, 0.68]\); the same under nucleus sampling), and not distinguishably from chance at ten (C.10; a descriptive split). The model has no state outside the window, so this trace is in its text, in a form the literal-match readout does not detect: a longer fast clock, not a slow one.

\begin{figure}
\centering
\includegraphics[width=\linewidth,keepaspectratio]{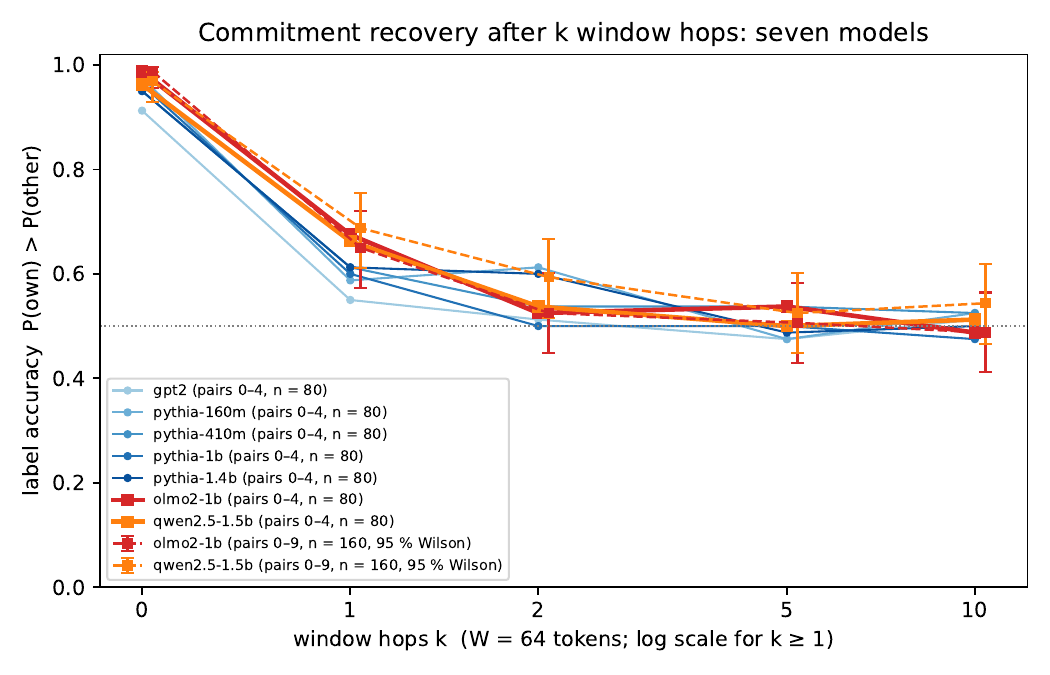}
\caption{\textbf{Fig. 6.} The own-dynamics test on seven models. Commitment recovery against window hops for the seven models: the five of Exp 1′ on pairs 0--4 (\(n = 80\)) and the two current models on pairs 0--4 (solid) and on all pairs (\(n = 160\), dashed, 95 \% intervals); chance line. From \texttt{exp1e\_model\_families.py} on the result files.}
\end{figure}

Three things follow. In the terms of §2.4, a present model has one slow clock for a commitment, and it is storage --- the context, or the model's own restatement of the value --- read back by copying; the dynamics supply none of their own for the value beyond that: it survives about one window after its text is gone, two in one model --- the order of the fast clock, whatever the window's length --- at every size, in every family and under every decoder tested. The dynamics do have slower modes --- a sense once produced is kept, where a sense word appears at all, and the subject persists for a hop or two (topic persistence \(0.25\)--\(0.42\) at \(k = 1\) and \(0.01\)--\(0.05\) at \(k = 10\), pure and nucleus sampling at \(W = 64\)) --- but the cells that would separate the subject's clock from the value's, on topic and not restated, hold \(n = 1\)--\(14\) beyond the first hop in the nucleus runs at \(W = 64\). What the test establishes is that no clock on the \emph{value}, the label, outlasts the window; whether one on the subject does is not resolved by this design. That is the leak of §5.1, and it is what an objective that conserves nothing permits. The hypothesis is therefore not supported as a description of present models and is unrefuted as a prescription; the measurement gives it a baseline, chance, and a target. And the toy's depth-level split holds in direction on real networks, while two of its quantitative details, the factor-3 spread and the source of non-normality, do not.

\hypertarget{discussion}{%
\section{5. Discussion}\label{discussion}}

\hypertarget{which-quantity}{%
\subsection{5.1 Which quantity}\label{which-quantity}}

Proposition 3 and its converse say that a model with long memory is not a model that might benefit from a conserved quantity; it already has one on the horizon of its memory --- a sector that leaks on a longer scale, in the sense of §2.2--2.3, exactly for what is never forgotten and as a picture beyond that --- and the question is which. The hypothesis of this paper is that the quantity a language model must conserve is the set of \emph{commitments already made in its context} --- the facts stated, the entities introduced and their current states, the numbers, the constraints, the format --- held exactly, while the surface realisation is free to mix. This is Proposition 3 with the label named: the commitment sector is the conserved label, the wording within it is what thermalizes. Operationally, a commitment is what survives paraphrase: two contexts that differ only in wording carry the same label; two that differ in a name, a number or a stated fact do not. In the terms of §2.4, the commitments are the quantity on which the dynamics need a slow clock, and the one on which, measured, they have none.

Three existing practices are partial instances, and distinguishing them locates the hypothesis. Constrained decoding imposes a conserved sector from outside at generation time: PICARD rejects inadmissible tokens at each step to keep the output inside a target formal language {[}19{]}, and grammar-constrained decoding guarantees a given grammar without fine-tuning {[}20{]} --- the label is a parser state, conserved exactly in the second, and the model's distribution is only reweighted within the sector: Proposition 3 in operation, for syntactic commitments. Entity tracking is the semantic case, learned rather than imposed: pretrained transformers carry linearly readable representations of entity states that update as a discourse proceeds {[}21{]}, but among the models tested in {[}22{]} only those pretrained on large amounts of code tracked entity state through a sequence of operations --- a quasi-conserved quantity, approximate, with no guarantee against leak. The working practice of agentic systems is the instance in the wild: a scratchpad or memory file the model is instructed to write and read back, and exact values --- quotations, numbers, identifiers --- handed to code, which conserves them deterministically while generation does the rest. The store is outside the stream, written under instruction rather than by the objective, and it exists because the dynamics do not carry the value (§4.3): the invariant is held by the store, the landscape is left to the model. The hypothesis is that it can be made exact, the commitment sector conserved by construction as a parser state is, with the landscape acting on the rest. It is a hypothesis with partial instances, not a result; Fig. 1b is the price of getting it only approximately right.

The physical analogue closer than the gas is potential vorticity {[}29{]}. In adiabatic, frictionless flow it is conserved following each fluid parcel, and under a suitable balance condition the PV distribution is sufficient to deduce the other dynamical fields --- the invertibility principle. Both properties have counterparts here: the label rides with the state (Proposition 3), and the long-run state is a function of the label alone (Corollary). Heating and friction are the sources that break PV conservation; the cross-sector leak of Fig. 1b plays the same role.

Two familiar failures of present models are these mechanisms by name. A model that loses track of a fact stated earlier in its context has leaked the label: from that point the error is \(O(1)\) in the horizon, and no reduction of \(\varepsilon\) repairs it (Fig. 1b). A model whose output does not stay inside one reading of an ambiguous context has never committed: in the terms of the Remark it has not entered a closed class, and there is nothing to conserve. The first is a failure of conservation, the second of absorption; §4.3 measured both.

\hypertarget{existing-constructions-as-instances}{%
\subsection{5.2 Existing constructions as instances}\label{existing-constructions-as-instances}}

Three architectures already impose a bound of the kind §3 describes, and are evidence that the cost is bearable. Unitary recurrent networks make the recurrent matrix norm-preserving by construction {[}23{]} --- an invariant. The modern Hopfield formulation of attention has an energy bounded below and decreasing under the update, one step of which equals transformer attention {[}24{]}, and the Energy Transformer minimises an engineered token energy {[}25{]} --- landscapes, imposed by hand. Each was motivated by a separate pathology; they are instances of one principle. The unitary case also shows the limit: conserving \emph{all} information is \(\delta = 1\) everywhere, a manifold with no landscape, and these networks proved too rigid and were extended with non-normal structure {[}16, 17{]} --- a transient, the mechanism of §3, not a landscape. Physics conserves a few quantities exactly and lets the rest thermalize; §4 adds that a conserved norm alone yields a degenerate attractor. The invariant has to be chosen for the landscape it induces.

\hypertarget{limits}{%
\subsection{5.3 Limits}\label{limits}}

Constraints purchase stability at a cost in expressivity; whether a principled invariant leaves sufficient capacity is open, and we do not answer it. The model of §4 omits value maps, masks and feed-forward blocks, and establishes the growth classes, the well-posedness of the bounded phase portrait and the location of the non-normality on an idealisation. An invariant does not by itself remove the familiar input sensitivities of present models --- the swings of up to tens of points under meaning-preserving changes of prompt format {[}26{]} --- and does not distinguish perturbations that should change the answer from those that should not; both are questions about the landscape. The own-dynamics test was run under three decoders with the same outcome at ten hops (§4.3; at temperature \(0.7\) one model holds \(0.61\) at \(k = 5\), \(2.9\) standard errors above chance, and loops); what the decoder changes is how often the model restates the value --- at \(W = 64\), \(9\)--\(17\%\) of trajectories by the first hop under pure sampling, \(16\)--\(18\%\) under nucleus, \(24\)--\(39\%\) at temperature \(0.7\) --- and restatement is the main route by which a value survives, in six of the seven models (§4.3). Others reach a related conclusion from other premises: an energy-based world-model programme {[}27{]}; the argument from empirical failure that conservation laws belong in architectures {[}2{]}; a Noether treatment of training dynamics in the continuous-time limit {[}28{]}. Our contribution is to locate the necessity in the kind of object the model is.

One consequence is where the conserved sector can live. In present models the only store is the window: a commitment is carried while the text stating it is in view and, as §4.3 measures, not after, because nothing in the objective asks the stream to re-encode it. The stream itself cannot be the store, and a longer context is not the answer by itself: a key--value cache (the stored keys and values of every earlier token, which attention reads) stores the commitment, append-only, for as long as it lasts, and the in-window recovery of §4.3 is that storage read back by copying. The same separation is measured on a fixed stream in {[}42{]}: under attention-sink streaming, generation stays stable over inputs of 128K tokens while a binding that has left the cache is recalled at chance from two cache-lengths on, and a recurrent state or a retrieval store extends the horizon of access --- which {[}42{]} distinguishes from the horizon of stability; doubling the cache, they report, moves the loss in tokens and not in windows, as §4.3 finds at \(W = 256\). The test of §4.3 differs in that the stream is the model's own continuation, so the store includes its own restatement. But Proposition 3 asks for more, that the kernel keep every next-token distribution inside the sector, and whether generation contradicts a commitment still in context is not measured here. At \(W = 256\) the per-hop curve is the one measured at \(64\) (§4.3): a longer window moves the hop at which the label is lost and leaves the per-hop leak where it was (the model restates both values somewhat more often in the longer window; C.6). What Proposition 3 requires of any store --- a longer window, a retrieval store, a memory architecture --- is that the label be a function of a state the dynamics cannot drift: a state that commitments write and generation does not overwrite, as the parser state of constrained decoding is. Which store satisfies this is an architectural question; that one must is the point.

Two controlled experiments would turn the comparisons of §4.3 into results, and both require training rather than measurement: the same small model trained twice from the same data order with the LayerNorm placement toggled, which would attribute the state-bound effect to the placement alone --- for the growth of the state itself that comparison exists at 400M--3.2B parameters {[}45{]}, hidden-state magnitude growing with depth under pre-LN and flat under post-LN over five seeds, though at a much worse post-LN loss, so not at matched loss; what remains is the perturbation followed through depth with the readout separated from the norm; and an architecture that carries the commitment sector across window hops --- an explicit state that commitments write and that the dynamics cannot drift --- trained against its own baseline and put through the own-dynamics test, which would make the hypothesis a result or refute it. Both are the next step; neither is within this paper.

\hypertarget{conclusion}{%
\section{6. Conclusion}\label{conclusion}}

The local rule sets the rate; the structure sets the class; improving the rate never changes the class. Over depth the structure is the normalization scheme, over position the Dobrushin coefficient of the model's own kernel, in physics the conservation law --- and at the second level, the one that matters for a language model, the objective controls the rate and reaches the class only through a forgetting coefficient on contexts it does not see. A conserved quantity is memory that survives mixing; for a finite system the converse holds exactly for what is never forgotten (Appendix A), and, as a picture we do not prove, as a separation of scales for what is forgotten slowly --- so a model with long memory has one on that horizon whether or not it was designed in. Two familiar failures --- a fact lost mid-context, an ambiguity never resolved --- are a leak of the label and a failure to commit. Scaling improves the rate; the wall is the class. The question with the form physics knows how to answer is which quantity to conserve, and our hypothesis names one: the commitments a model has already made. Present models, measured, have a slow clock for a commitment only while its text is stored --- by the context or by their own restatement --- and none in their dynamics beyond one or two hops, at every size, family, decoder and window length tested; that is the baseline.

The two controlled experiments of §5.3 --- the LayerNorm placement toggled in training, and an architecture that carries the commitment sector across the window, trained against this baseline --- are the next step; both are in preparation and will be reported separately.

\begin{center}\rule{0.5\linewidth}{0.5pt}\end{center}

\hypertarget{appendix-a.-proofs}{%
\section{Appendix A. Proofs}\label{appendix-a.-proofs}}

\textbf{Proposition 1.} \(\|\sum_j A_{ij} z_j\| \le \sum_j A_{ij}\|z_j\| \le \max_j \|z_j\|\) by convexity. Under (U), with \(M(t) = \max_i \|x_i(t)\|\), \(\tfrac{d}{dt}\|x_i\| \le \|\dot x_i\| \le gM\), so \(D^+M \le gM\) with \(D^+\) the upper right Dini derivative (the maximum of finitely many differentiable functions need not be differentiable), and \(M(t) \le M(0)e^{gt}\). Under (C) the summands have unit norm, so \(\|\dot x_i\| \le g\). Under (I), \(\langle x, P_x v\rangle = \langle x, v\rangle - \langle x, v\rangle = 0\) for every \(v\), so \(\langle x_i, \dot x_i\rangle = 0\) and \(\tfrac{d}{dt}\|x_i\|^2 = 0\). (With the un-normalized \(I - xx^{\top}\) this holds only on the unit sphere: writing \(D = \sum_j A_{ij} x_j\) for the attention average, \(\tfrac{d}{dt}\tfrac12\|x\|^2 = g\langle x, D\rangle(1 - \|x\|^2)\), so the reduction needs unit tokens; {[}5{]} keeps tokens on the unit sphere as its model of layer normalization, and the code does the same.) Equality in the first chain requires all \(z_j\) with \(A_{ij} > 0\) to have equal norm and direction; softmax weights are all positive, so under (U) all tokens must be equal, and under (C) all unit copies \(y_j\) must be equal. \(\square\)

\textbf{Proposition 2.} Telescoping, \(\mu P^T - \mu Q^T = \sum_{k=0}^{T-1} \mu P^{k}(P - Q)\,Q^{T-1-k}\). Each \(\mu P^k(P-Q)\) is a signed measure of zero mass with total variation at most \(\varepsilon\), since \(\mu P^k\) is a probability measure and each row difference has TV \(\le \varepsilon\). For a zero-mass signed measure \(\nu\), \(\mathrm{TV}(\nu Q) \le \delta(Q)\,\mathrm{TV}(\nu)\) (the contraction property that characterises the Dobrushin coefficient {[}8{]}), and \(\delta(Q^m) \le \delta(Q)^m\) by submultiplicativity. Sum over \(k\). \(\square\)

\textbf{Proposition 3.} The chain is block-diagonal in \(\ell\). Apply Proposition 2 within each block; the mass of each block is invariant under both kernels, so the label law is reproduced exactly and the within-block errors, weighted by the invariant block masses \(m_\ell\), add to \(\sum_\ell m_\ell\, \varepsilon/(1 - \delta_\ell) \le \varepsilon/(1 - \max_\ell \delta_\ell)\). Two states in different blocks have disjoint one-step futures, so \(\delta(Q) = 1\). \(\square\)

\textbf{Corollary (inversion).} Within sector \(\ell\) the restricted kernel \(Q_\ell\) has \(\delta(Q_\ell) = \delta_\ell < 1\), so by the contraction property it has a unique stationary law \(\pi_\ell\) and \(\mathrm{TV}(\nu Q_\ell^T, \pi_\ell) \le \delta_\ell^T\) for every probability vector \(\nu\) on the sector. Sector masses are invariant, so \(\mu Q^T \to \sum_\ell m_\ell \pi_\ell\). \(\square\)

\textbf{Remark (converse).} For probability vectors on a finite set, \(\mathrm{TV}(p, q) = 1\) iff \(p\) and \(q\) have disjoint supports. If \(Q\) has two closed classes, states in different classes have disjoint \(k\)-step supports for every \(k\); if a closed class has period \(p \ge 2\), states in different cyclic classes do. Conversely, if \(Q\) has a single closed class and it is aperiodic, then \(Q^k(h,\cdot)\) converges to the same stationary distribution for every \(h\) (transient states are absorbed) {[}8, Theorem 4.7{]}, so for large \(k\) no two rows of \(Q^k\) have disjoint support and \(\delta(Q^k) < 1\). \(\square\)

\textbf{Two-cluster reduction and eq. (6).} With \(n/2\) tokens at \(a\) and \(n/2\) at \(b\), \(|a| = |b| = 1\), \(\langle a, b\rangle = \cos\theta\), symmetry keeps the configuration two-cluster. The attention weight from \(a\) to \(b\) is \(s = \sigma(-\beta(1 - \cos\theta))\) with \(\sigma\) the logistic function, and \(\dot\theta = -2g\,s\sin\theta\). This is the equiangular equation of {[}5, Theorem 6.8 and eq. (6.9), numbering of the arXiv version{]} at \(n = 2\), derived there for orthogonal initial tokens, \(\gamma(0) = 0\), so that \(\gamma = \cos\theta\) stays in \([0, 1)\); here the same symmetry argument is continued to \(\gamma < 0\), and the equation is used at the antipodal fixed point \(\gamma = -1\), which that case does not reach. At \(\theta = \pi\), \(\sin\theta = 0\): an exact fixed point. Writing \(\theta = \pi - \varphi\), \(\dot\varphi = 2g\,\sigma(-\beta(1+\cos\varphi))\sin\varphi \simeq 2g\,\sigma(-2\beta)\,\varphi\), which is (6). At consensus (\(x_i = c\)) the tangent linearization is \(\dot v_i = g(\bar v - v_i)\), independent of \(\beta\) at first order, symmetric, with eigenvalue \(-g\) of multiplicity \((n-1)(d-1)\) and \(0\) of multiplicity \(d - 1\).

\hypertarget{appendix-b.-methods-and-supplementary-tables}{%
\section{Appendix B. Methods and supplementary tables}\label{appendix-b.-methods-and-supplementary-tables}}

\emph{Map of this appendix.} Each table is listed with the paragraph of §4.2 that rests on it.

\begin{longtable}[]{@{}
  >{\raggedright\arraybackslash}p{(\columnwidth - 4\tabcolsep) * \real{0.0882}}
  >{\raggedright\arraybackslash}p{(\columnwidth - 4\tabcolsep) * \real{0.4559}}
  >{\raggedright\arraybackslash}p{(\columnwidth - 4\tabcolsep) * \real{0.4559}}@{}}
\toprule\noalign{}
\begin{minipage}[b]{\linewidth}\raggedright
table
\end{minipage} & \begin{minipage}[b]{\linewidth}\raggedright
what it holds
\end{minipage} & \begin{minipage}[b]{\linewidth}\raggedright
used in
\end{minipage} \\
\midrule\noalign{}
\endhead
\bottomrule\noalign{}
\endlastfoot
B1a & growth classes and the saddle across \((n, d)\) & §4.2 \emph{three bounds} and \emph{saddles} paragraphs; §4.1 \\
B1b & non-normality of the attention geometry against \(d\) & §4.2 \emph{non-normality} paragraph; Fig. 3b \\
B2 & cluster count under (I) by \((d, \beta)\) & §4.2 \emph{phase portrait} and \emph{which saddles are visited} paragraphs; Figs 2b, 3a \\
B3 & perturbation amplification over depth, by scheme and \(\beta\) & §4.2 \emph{robustness} paragraph \\
B4 & largest eigenvalue and duration of every metastable plateau; drift check & §4.2 \emph{saddles} paragraph (lifetimes) \\
Fig. 1 data & the two Markov chains of §2.2--2.3 & §2.2, §2.3 \\
\end{longtable}

\emph{Integration.} Forward Euler, \(\Delta t = 5 \times 10^{-3}\) (growth, robustness) or \(10^{-2}\) (clustering, lifetimes); for (I) a retraction to the sphere after each step removes numerical drift. Cluster count by single-linkage at chord distance \(0.05\) between unit vectors. Tangent Jacobian \(J_T = B^{\top} J B\) with \(B\) an orthonormal basis of \(\{v : \langle v_i, x_i\rangle = 0\}\) and \(J\) the finite-difference Jacobian of the projected field (step \(10^{-6}\)). Propagator norm \(\max_t \|e^{J_T t}\|_2\) (spectral norm) on a 300-point grid. Code: \texttt{toy\_markov2.py} (Fig. 1), \texttt{altafini\_check.py} (the two-cluster eigenvalue \(\lambda_j - \lambda_k\tanh\beta\) against a finite-difference tangent Jacobian for diagonal value maps, and eq. (6) at \(V = I\)), \texttt{toy\_v2.py}, \texttt{toy\_v2\_runs.py} (Tables 1, B3), \texttt{toy\_v2\_dsweep.py} (Tables B1a, B1b), \texttt{toy\_v2\_cluster\_N.py} (Table B2), \texttt{toy\_v2\_plateau\_eig.py} (Table B4); \texttt{check\_math.py} verifies Props 1--3, the Remark and both reductions numerically; all seed-fixed; numpy 2.5, scipy 1.18.

\emph{Table B1a. Dimension and token-count sweep (seed 11): growth classes and the saddle.} Growth: second-half fits over the recorded points \(t = 6, \dots, 11\); (U) log-slope, (C) linear slope, (I) final mean norm. Saddle: worst-case ratio of the computed unstable eigenvalue to eq. (6) over \(\beta \in \{0.5, 1, 2, 3, 4\}\), and the dimension of the unstable subspace.

\begin{longtable}[]{@{}
  >{\raggedright\arraybackslash}p{(\columnwidth - 12\tabcolsep) * \real{0.1429}}
  >{\raggedright\arraybackslash}p{(\columnwidth - 12\tabcolsep) * \real{0.1429}}
  >{\raggedright\arraybackslash}p{(\columnwidth - 12\tabcolsep) * \real{0.1429}}
  >{\raggedright\arraybackslash}p{(\columnwidth - 12\tabcolsep) * \real{0.1429}}
  >{\raggedright\arraybackslash}p{(\columnwidth - 12\tabcolsep) * \real{0.1429}}
  >{\raggedright\arraybackslash}p{(\columnwidth - 12\tabcolsep) * \real{0.1429}}
  >{\raggedright\arraybackslash}p{(\columnwidth - 12\tabcolsep) * \real{0.1429}}@{}}
\toprule\noalign{}
\begin{minipage}[b]{\linewidth}\raggedright
\(n\)
\end{minipage} & \begin{minipage}[b]{\linewidth}\raggedright
\(d\)
\end{minipage} & \begin{minipage}[b]{\linewidth}\raggedright
(U) rate, \(\beta{=}1\) / \(5\)
\end{minipage} & \begin{minipage}[b]{\linewidth}\raggedright
(C) slope, \(\beta{=}1\) / \(5\)
\end{minipage} & \begin{minipage}[b]{\linewidth}\raggedright
(I) norm
\end{minipage} & \begin{minipage}[b]{\linewidth}\raggedright
saddle ratio
\end{minipage} & \begin{minipage}[b]{\linewidth}\raggedright
unstable dirs
\end{minipage} \\
\midrule\noalign{}
\endhead
\bottomrule\noalign{}
\endlastfoot
32 & 3 & 0.998 / 0.998 & 0.76 / 0.92 & 1.000 & 1.0000 & 2 \\
32 & 8 & 0.999 / 0.998 & 0.95 / 0.85 & 1.000 & 1.0000 & 7 \\
32 & 32 & 0.999 / 0.998 & 0.98 / 0.75 & 1.000 & 1.0001 & 31 \\
32 & 128 & 0.999 / 0.998 & 0.98 / 0.78 & 1.000 & 1.0001 & 127 \\
64 & 3 & 0.998 / 0.998 & 0.83 / 0.91 & 1.000 & 1.0000 & 2 \\
128 & 3 & 0.998 / 0.998 & 0.52 / 0.87 & 1.000 & 1.0000 & 2 \\
64 & 8 & 1.000 / 0.998 & 0.93 / 0.81 & 1.000 & 1.0001 & 7 \\
128 & 8 & 1.000 / 0.998 & 0.95 / 0.75 & 1.000 & 1.0003 & 7 \\
\end{longtable}

\emph{Table B1b. Non-normality index of the attention geometry against \(d\) (seed 11).} Random configurations on the sphere, \(n = 32\), \(V = I\), mean over \(N\) samples (\(N = 12\); \(N = 8\) at \(d = 128\)); range over \(\beta \in \{0.5, 2, 5\}\); mean \(|\cos|\) between initial tokens.

\begin{longtable}[]{@{}
  >{\raggedright\arraybackslash}p{(\columnwidth - 8\tabcolsep) * \real{0.2000}}
  >{\raggedright\arraybackslash}p{(\columnwidth - 8\tabcolsep) * \real{0.2000}}
  >{\raggedright\arraybackslash}p{(\columnwidth - 8\tabcolsep) * \real{0.2000}}
  >{\raggedright\arraybackslash}p{(\columnwidth - 8\tabcolsep) * \real{0.2000}}
  >{\raggedright\arraybackslash}p{(\columnwidth - 8\tabcolsep) * \real{0.2000}}@{}}
\toprule\noalign{}
\begin{minipage}[b]{\linewidth}\raggedright
\(d\)
\end{minipage} & \begin{minipage}[b]{\linewidth}\raggedright
mean \(\lvert\cos\rvert\)
\end{minipage} & \begin{minipage}[b]{\linewidth}\raggedright
no mask
\end{minipage} & \begin{minipage}[b]{\linewidth}\raggedright
causal mask
\end{minipage} & \begin{minipage}[b]{\linewidth}\raggedright
mask / no mask (same \(\beta\))
\end{minipage} \\
\midrule\noalign{}
\endhead
\bottomrule\noalign{}
\endlastfoot
3 & 0.51 & 0.021--0.040 & 0.18--0.27 & 4--13 \\
8 & 0.29 & 0.015--0.022 & 0.11--0.17 & 6--11 \\
32 & 0.14 & 0.005--0.012 & 0.076--0.094 & 7--19 \\
128 & 0.07 & 0.0013--0.0041 & 0.048--0.052 & 13--37 \\
\end{longtable}

The saddle Jacobian is symmetric at every \((n, d)\) (asymmetry \(\le 6 \times 10^{-8}\), finite-difference level); its non-normality index is \(0\) throughout.

\emph{Table B2. Cluster count under (I), \(n = 32\), \(N = 6\) initial conditions per cell (seed 23), integrated to \(t = 400\).} Median {[}min, max{]} of the cluster count at the stated depth; number of runs reaching consensus by \(t = 400\) and the median time; mean self-attention weight \(A_{ii}\) at \(t = 0\).

\begin{longtable}[]{@{}
  >{\raggedright\arraybackslash}p{(\columnwidth - 18\tabcolsep) * \real{0.1000}}
  >{\raggedright\arraybackslash}p{(\columnwidth - 18\tabcolsep) * \real{0.1000}}
  >{\raggedright\arraybackslash}p{(\columnwidth - 18\tabcolsep) * \real{0.1000}}
  >{\raggedright\arraybackslash}p{(\columnwidth - 18\tabcolsep) * \real{0.1000}}
  >{\raggedright\arraybackslash}p{(\columnwidth - 18\tabcolsep) * \real{0.1000}}
  >{\raggedright\arraybackslash}p{(\columnwidth - 18\tabcolsep) * \real{0.1000}}
  >{\raggedright\arraybackslash}p{(\columnwidth - 18\tabcolsep) * \real{0.1000}}
  >{\raggedright\arraybackslash}p{(\columnwidth - 18\tabcolsep) * \real{0.1000}}
  >{\raggedright\arraybackslash}p{(\columnwidth - 18\tabcolsep) * \real{0.1000}}
  >{\raggedright\arraybackslash}p{(\columnwidth - 18\tabcolsep) * \real{0.1000}}@{}}
\toprule\noalign{}
\begin{minipage}[b]{\linewidth}\raggedright
\(d\)
\end{minipage} & \begin{minipage}[b]{\linewidth}\raggedright
\(\beta\)
\end{minipage} & \begin{minipage}[b]{\linewidth}\raggedright
\(A_{ii}(0)\)
\end{minipage} & \begin{minipage}[b]{\linewidth}\raggedright
\(t=10\)
\end{minipage} & \begin{minipage}[b]{\linewidth}\raggedright
\(t=50\)
\end{minipage} & \begin{minipage}[b]{\linewidth}\raggedright
\(t=100\)
\end{minipage} & \begin{minipage}[b]{\linewidth}\raggedright
\(t=200\)
\end{minipage} & \begin{minipage}[b]{\linewidth}\raggedright
\(t=400\)
\end{minipage} & \begin{minipage}[b]{\linewidth}\raggedright
consensus
\end{minipage} & \begin{minipage}[b]{\linewidth}\raggedright
\(t_{\rm cons}\) (range)
\end{minipage} \\
\midrule\noalign{}
\endhead
\bottomrule\noalign{}
\endlastfoot
3 & 1 & 0.07 & 1 {[}1,2{]} & 1 & 1 & 1 & 1 & 6/6 & 8 (6--13) \\
3 & 3 & 0.17 & 2 {[}1,3{]} & 2 {[}1,2{]} & 1 {[}1,2{]} & 1 & 1 & 6/6 & 70.5 (9--111) \\
3 & 6 & 0.31 & 4 {[}3,5{]} & 2.5 {[}2,3{]} & 2 {[}2,3{]} & 2 {[}2,3{]} & 2 {[}2,2{]} & 0/6 & --- \\
3 & 9 & 0.40 & 5 {[}5,6{]} & 3.5 {[}3,4{]} & 3.5 {[}3,4{]} & 3 {[}3,4{]} & 3 {[}2,3{]} & 0/6 & --- \\
8 & 6 & 0.68 & 6 {[}3,7{]} & 2 {[}2,3{]} & 2 {[}2,3{]} & 2 & 2 & 0/6 & --- \\
8 & 9 & 0.87 & 13 {[}10,16{]} & 5.5 {[}5,6{]} & 4.5 {[}4,6{]} & 4 {[}3,5{]} & 3 {[}2,5{]} & 0/6 & --- \\
32 & 6 & 0.88 & 18.5 {[}10,20{]} & 1 {[}1,2{]} & 1 & 1 & 1 & 6/6 & 20.5 (14--58) \\
32 & 9 & 0.99 & 32 {[}31,32{]} & 14.5 {[}12,17{]} & 5.5 {[}4,7{]} & 3.5 {[}1,5{]} & 2.5 {[}1,4{]} & 1/6 & 196 \\
128 & 6 & 0.92 & 32 & 1 & 1 & 1 & 1 & 6/6 & 15 (15--16) \\
128 & 9 & 0.995 & 32 & 31.5 {[}31,32{]} & 18.5 {[}13,21{]} & 1 {[}1,2{]} & 1 & 6/6 & 173 (140--226) \\
\end{longtable}

At \(\beta \le 3\) every run at every \(d\) reaches consensus by \(t \le 14\) except \(d = 3\), \(\beta = 3\) (range \(9\)--\(111\)). Rows for \(d = 8, 32, 128\) at \(\beta \le 3\) omitted (all \(6/6\), \(t_{\rm cons} = 6\)--\(14\)).

\emph{Table B3. Perturbation amplification over depth \(t = 12\), \(\|\eta\| = 10^{-3}\), \(N = 10\) initial conditions per row; mean / max.} Absolute: \(\|x'(t) - x(t)\| / \|\eta\|\). Angular: mean angle between corresponding tokens, normalised by its initial value. From \texttt{toy\_v2\_runs.py}.

\begin{longtable}[]{@{}llll@{}}
\toprule\noalign{}
scheme & \(\beta\) & absolute & angular \\
\midrule\noalign{}
\endhead
\bottomrule\noalign{}
\endlastfoot
(U) & 1 & \(2.0\times10^5\) / \(3.7\times10^5\) & 2.37 / 4.86 \\
(C) & 1 & 8.0 / 15.7 & 1.23 / 3.15 \\
(I) & 1 & 0.79 / 1.97 & 0.89 / 2.23 \\
(U) & 5 & \(6.6\times10^6\) / \(3.3\times10^7\) & 13.6 / 60.8 \\
(C) & 5 & 17.5 / 26.5 & 1.53 / 2.61 \\
(I) & 5 & 8.0 / 67.0 & 5.88 / 46.6 \\
\end{longtable}

\emph{Plateau escape rates (\texttt{toy\_v2\_plateau\_eig.py}, seed 31; Table B4).} Scheme (I), \(n = 32\), \(d = 3\), \(g = 1\), six fresh initial conditions at each of \(\beta = 6, 9\), integrated to \(t = 400\) (\(\Delta t = 10^{-2}\)), cluster count recorded every unit of \(t\); a plateau is a maximal interval of constant cluster count \(\ge 2\) lasting at least five units. At the plateau midpoint \(\lambda_{\max}\) is the largest real eigenvalue of the finite-difference tangent Jacobian (\(V = I\), no mask). A plateau that reaches the end of the run has \(\lambda_{\max}(400 - t_0) \lesssim 1\). Results: all \(30\) plateaus have \(\lambda_{\max} > 0\); the \(17\) ended plateaus longer than five units give \(\lambda_{\max}\times\text{duration} = 2.3\)--\(5.0\) (growth of the escape mode by \(10\)--\(150\)), the \(12\) censored ones \(\lambda_{\max}(400 - t_0) \le 0.85\); the six two-cluster plateaus sit at \(139°\)--\(178°\) with sizes \(7/25\) to \(15/17\) and escape \(1.4\)--\(29\times\) faster than eq. (6), which assumes \(180°\) and equal sizes. One five-unit plateau at the detection threshold (\(\beta = 6\), three clusters, \(\lambda_{\max}\times\text{duration} = 0.11\)) is excluded from the quoted range and kept in the result file. \emph{Drift check (\texttt{toy\_v2\_plateau\_drift.py}, same seed and code path, states kept).} For each of the \(18\) plateaus that ended, the clusters at \(t_0\) are taken with their sizes \(m_1, m_2\) and angle \(\theta_0\), and for every pair the time for \(\dot\theta = -g\,(w_{12} + w_{21})\sin\theta\), \(w_{12} = m_2 e^{\beta\cos\theta}/(m_1 e^{\beta} + m_2 e^{\beta\cos\theta})\), to bring the pair to chord \(0.05\) is computed by quadrature, the other clusters ignored. The smallest such time is the prediction: the pair it names is the pair that merges in \(18\) of \(18\), starting at \(55°\)--\(107°\), and duration over predicted time is \(1.03\)--\(1.76\) (median \(1.10\); durations are in whole time units). The earlier reading of \(\lambda_{\max}\times\text{duration}\) as the logarithmic growth of one unstable mode from a state near a saddle is withdrawn: the eigenvalue form \(\lambda_{\max}\tau = \ln(\varphi_{\text{exit}}/\varphi_0) + O(1)\) fails on these plateaus (check run by the cluster-lifetime note, in preparation), and the range \(2.3\)--\(5.0\) is a description of them. \emph{Range of eq. (6) (\texttt{cone\_check.py}).} For equal clusters at tilt \(\varphi\) from the antipode, the exact closing speed of the two-cluster equation over the saddle law \(2g\,\sigma(-2\beta)\,\varphi\) is \(1.02\), \(1.09\), \(1.41\), \(2.13\) at \(\varphi = 5°, 10°, 20°, 30°\) for \(\beta = 6\) and \(1.03\), \(1.14\), \(1.69\), \(3.19\) for \(\beta = 9\), against \(e^{\beta\varphi^2/2}\) = \(1.02\), \(1.10\), \(1.44\), \(2.28\) and \(1.03\), \(1.15\), \(1.73\), \(3.43\); on the six two-cluster plateaus of Table B4 the computed \(\lambda_{\max}\) over the pair formula at the measured sizes and angle is \(0.969\)--\(1.032\).

\emph{Table B4. Largest tangent eigenvalue at the midpoint of every metastable plateau, grouped by \(\beta\) and cluster count; \(\tau\) the plateau duration, \(t_0\) its start. From \texttt{toy\_v2\_plateau\_eig.py}.}

\begin{longtable}[]{@{}
  >{\raggedright\arraybackslash}p{(\columnwidth - 10\tabcolsep) * \real{0.1667}}
  >{\raggedright\arraybackslash}p{(\columnwidth - 10\tabcolsep) * \real{0.1667}}
  >{\raggedright\arraybackslash}p{(\columnwidth - 10\tabcolsep) * \real{0.1667}}
  >{\raggedright\arraybackslash}p{(\columnwidth - 10\tabcolsep) * \real{0.1667}}
  >{\raggedright\arraybackslash}p{(\columnwidth - 10\tabcolsep) * \real{0.1667}}
  >{\raggedright\arraybackslash}p{(\columnwidth - 10\tabcolsep) * \real{0.1667}}@{}}
\toprule\noalign{}
\begin{minipage}[b]{\linewidth}\raggedright
\(\beta\)
\end{minipage} & \begin{minipage}[b]{\linewidth}\raggedright
clusters
\end{minipage} & \begin{minipage}[b]{\linewidth}\raggedright
plateaus (ended / to \(t = 400\))
\end{minipage} & \begin{minipage}[b]{\linewidth}\raggedright
\(\lambda_{\max}\)
\end{minipage} & \begin{minipage}[b]{\linewidth}\raggedright
\(\lambda_{\max}\,\tau\), ended
\end{minipage} & \begin{minipage}[b]{\linewidth}\raggedright
\(\lambda_{\max}(400-t_0)\), to \(t = 400\)
\end{minipage} \\
\midrule\noalign{}
\endhead
\bottomrule\noalign{}
\endlastfoot
6 & 2 & 6 (0 / 6) & \(1.7\times10^{-5}\)--\(3.6\times10^{-4}\) & --- & ≤ 0.14 \\
6 & 3 & 5 (5 / 0) & \(1.4\times10^{-2}\)--\(8.9\times10^{-2}\) & 0.11--2.67 & --- \\
6 & 4 & 3 (3 / 0) & \(4.2\times10^{-2}\)--\(5.2\times10^{-1}\) & 3.29--4.13 & --- \\
9 & 3 & 5 (0 / 5) & \(1.5\times10^{-4}\)--\(3.4\times10^{-3}\) & --- & ≤ 0.85 \\
9 & 4 & 5 (4 / 1) & \(1.7\times10^{-3}\)--\(8.5\times10^{-2}\) & 2.37--2.75 & ≤ 0.60 \\
9 & 5 & 5 (5 / 0) & \(2.5\times10^{-2}\)--\(4.6\times10^{-1}\) & 2.57--5.02 & --- \\
9 & 6 & 1 (1 / 0) & \(5.8\times10^{-1}\) & 4.07 & --- \\
\end{longtable}

\emph{Figure 1 data (\texttt{toy\_markov2.py}, seed 5).} (a) Non-mixing: \(8\)-state deterministic cycle; model jumps to a wrong successor with probability \(\varepsilon\); \(\delta(Q) = 1\); \(e(10, 50, 100, 400) = 0.096, 0.39, 0.62, 0.76\) at \(\varepsilon = 0.01\) and \(0.049, 0.22, 0.39, 0.77\) at \(\varepsilon = 0.005\). Mixing: Dirichlet rows, \(\delta = 0.636\) (\(0.625\)); \(e(400) = 0.0047\) (\(0.0020\)) against bound \(0.027\) (\(0.013\)). (b) Conserved sector: two \(4\)-state blocks, within-sector \(\delta = 0.69\), whole-chain \(\delta = 1\); \(e(400) = 0.0040\), peak \(0.0055\); label mass \(0.362544\) initial, true and model. Leak \(10^{-2}\): \(e(50) = 0.087\), \(e(400) = 0.137\); model label mass \(0.500\).

\begin{center}\rule{0.5\linewidth}{0.5pt}\end{center}

\hypertarget{appendix-c.-trained-model-measurements-methods-rules-and-tables}{%
\section{Appendix C. Trained-model measurements: methods, rules and tables}\label{appendix-c.-trained-model-measurements-methods-rules-and-tables}}

All runs are in the repository under \texttt{experiments/trained-models/} (scripts, result JSON, \texttt{results.md}); rules, templates and thresholds were committed before each run and not changed after. Models from the Hugging Face hub, fp32, CPU, deterministic; seeds recorded per trajectory. Residual stream read with forward hooks on the blocks (the library's final hidden state has the final LayerNorm applied and is not the residual stream). Position 0 (the beginning-of-sequence token, BOS) excluded from all per-token statistics.

\emph{Map of this appendix.} Each block names the experiment, the paragraph of the main text that rests on it, and its table, figure and registered rules. Table 2 (§4.3) holds the rules that bear on a claim; Table C0 below holds the sanity rules, the control bands and every registered expectation, with outcomes, so that the two tables together are the complete list (the two control bands and the post-LN half of the Exp 2 rule appear in both).

\begin{longtable}[]{@{}
  >{\raggedright\arraybackslash}p{(\columnwidth - 6\tabcolsep) * \real{0.0505}}
  >{\raggedright\arraybackslash}p{(\columnwidth - 6\tabcolsep) * \real{0.4242}}
  >{\raggedright\arraybackslash}p{(\columnwidth - 6\tabcolsep) * \real{0.3030}}
  >{\raggedright\arraybackslash}p{(\columnwidth - 6\tabcolsep) * \real{0.2222}}@{}}
\toprule\noalign{}
\begin{minipage}[b]{\linewidth}\raggedright
block
\end{minipage} & \begin{minipage}[b]{\linewidth}\raggedright
experiment
\end{minipage} & \begin{minipage}[b]{\linewidth}\raggedright
used in
\end{minipage} & \begin{minipage}[b]{\linewidth}\raggedright
table, figure; rules
\end{minipage} \\
\midrule\noalign{}
\endhead
\bottomrule\noalign{}
\endlastfoot
C.1 & Exp 1, fixed-text influence: TV between two contexts along a fixed filler & §4.3 \emph{position}; Table 2 row 1 & Table C1; Fig. C1; R1--R3 \\
C.2 & Exp 2, norm growth: residual-stream norm against layer & §3; §4.3 \emph{depth}; Table 2 row 2; carrier ratios of C.7 & one conjunction \\
C.3 & Exp 3, non-normality of the attention Jacobian, four conditions & §4.3 \emph{depth}; Table 2 row 3 & Table C3; predictions P1--P3 \\
C.4 & Exp 1′, own-dynamics survival (with the scale and ambiguity arms): recovery of a commitment \(k\) window-hops after it left & §4.3 \emph{hypothesis test}; Table 2 row 6; §5.3; abstract & Table C4; Fig. 5a; R1′--R3′ \\
C.5 & Exp 1″, decoding control: the same under nucleus and temperature-0.7 sampling & §4.3 \emph{decoding control}; Table 2 row 7; §5.3 & Table C5; Figs 5b, 5c, C2; ±0.10 band, looping expectation \\
C.6 & Exp 1‴, window length: the same at \(W = 256\) & §4.3 \emph{window length}; Table 2 row 7; §5.3 & Table C6; Figs 5b, 5c, C3; ±0.10 band \\
C.7 & Exp 4, depth perturbation: amplification and angle of an input perturbation over depth & §4.3 \emph{depth}; Table 2 rows 4--5; abstract & Fig. 4; R1, R2 \\
C.8 & derived quantities: the Fano bound on the label information & §4.3 \emph{hypothesis test}; §2.3 & --- \\
C.9 & deviations from the specifications; readouts not repeated & --- & --- \\
C.10 & Exp 1⁗, model families: the Exp 1′ procedure on OLMo-2 1B and Qwen2.5-1.5B, pure and nucleus sampling & §4.3 \emph{model families}; Table 2 row 8; abstract & Table C10; Fig. 6; P1--P5, R1′--R3′ \\
\end{longtable}

\emph{Table C0. Sanity rules, control bands and registered expectations, in their registered form, with outcomes.}

\begin{longtable}[]{@{}
  >{\raggedright\arraybackslash}p{(\columnwidth - 4\tabcolsep) * \real{0.4359}}
  >{\raggedright\arraybackslash}p{(\columnwidth - 4\tabcolsep) * \real{0.1282}}
  >{\raggedright\arraybackslash}p{(\columnwidth - 4\tabcolsep) * \real{0.4359}}@{}}
\toprule\noalign{}
\begin{minipage}[b]{\linewidth}\raggedright
registered form
\end{minipage} & \begin{minipage}[b]{\linewidth}\raggedright
experiment
\end{minipage} & \begin{minipage}[b]{\linewidth}\raggedright
outcome
\end{minipage} \\
\midrule\noalign{}
\endhead
\bottomrule\noalign{}
\endlastfoot
R3: label recovery in context ≥ 0.9 & Exp 1 & met, 0.956--0.961 (C.1) \\
R3′: surface accuracy within {[}0.40, 0.60{]} for \(k \ge 2\) & Exp 1′, 1″, 1‴ & met, 16/16 runs on all pairs; on pairs 0--4 alone one miss, Pythia 410m nucleus \(W = 256\), 0.38 at \(k = 10\) (C.4--C.6) \\
nucleus within ±0.10 of pure on pairs 0--4 at every \(k \ge 1\) & Exp 1″ & met, largest difference 0.10 (C.5) \\
\(W = 256\) within ±0.10 of \(W = 64\), pure, pairs 0--4, at every \(k \ge 1\) & Exp 1‴ & met, largest difference 0.08 (C.6) \\
nucleus and temperature-0.7 sampling loop more often than pure sampling & Exp 1″ & met for temperature 0.7 (47 and 93 of 160 against 0--1 of 80), marginal for nucleus (2--7 of 160) (C.5) \\
scale arm, descriptive reading: the level at \(k = 1\) rises with size; slopes within ±0.3 & Exp 1′ & the level does not rise (0.09--0.11 above chance at every size); slopes spread 0.44 (C.4) \\
fourth readout: the total-variation distance between the two contexts' probe distributions falls toward 0 as the label is lost & Exp 1′ & does not approach zero in any cell; it measures the divergence of the generated text, not the label; not used (C.4) \\
post-LN half of the Exp 2 conjunction: ratio within {[}0.99, 1.01{]} & Exp 2 & missed by 0.0005 (0.9895); the rule as a whole is in Table 2 (C.2) \\
R3′: surface accuracy within {[}0.40, 0.60{]} for \(k \ge 2\) & Exp 1⁗ & met, 4/4 runs, on all pairs and on pairs 0--4 (C.10) \\
P5: nucleus within ±0.10 of pure at every \(k \ge 1\), all pairs, rounded to two decimals & Exp 1⁗ & met: OLMo-2 −0.04 / +0.09 / +0.06 / +0.05, Qwen2.5 0.00 / +0.01 / +0.04 / −0.02; on pairs 0--4 OLMo-2 at \(k = 2\) is +0.10, the edge of the band (C.10) \\
cross-machine check: the stored Pythia 160m run of Exp 1′ reproduced on the new machine, \(k = 0\) quantities within \(10^{-4}\), every accuracy inside the original 95 \% interval, same R1′--R3′ & Exp 1⁗ & met: \(k = 0\) quantities identical, 128 of 130 texts byte-identical, every accuracy equal (C.10) \\
\end{longtable}

\emph{Definitions used throughout.} A \emph{window-hop} is one generation of \(W\) tokens; the prefix has left the window at hop \(k = 1\) and the probe at hop \(k\) reads only the last \(W\) tokens (§4.3). \emph{Restated}: the own (or the other) slot value appears in the model's generated text up to the probe. \emph{Topic persistence.} the fraction of trajectories whose current window contains a content word of the prefix (the prefix's words minus a fixed stop-list of 107 function words, committed before the run), recomputed for the pure arm from the stored Exp 1′ texts. \emph{Loops (degenerate trajectories).} Commitment trajectories in which a 16-token sequence repeats more than three times; all are kept. \emph{Indices.} Commitment index of the own-dynamics ambiguity arm: for lexical templates \(c_k = |n_A - n_B|/(n_A + n_B)\) over sense-word counts in the generated text up to hop \(k\) (undefined, and reported separately, when no sense word occurs); for referential templates \(c_k = |P(A) - P(B)|/(P(A) + P(B))\) at the probe. Fixed-text ambiguity index of Fig. C1: \(c_T = |d_A - d_B|/(d_A + d_B)\) with \(d_{A,B} = \mathrm{TV}(p_X, p_{X_{A,B}})\) at filler position \(T\), \(X\) the ambiguous prefix and \(X_{A,B}\) its two disambiguations.

\hypertarget{c.1-fixed-text-influence-exp-1}{%
\subsection{C.1 Fixed-text influence (Exp 1)}\label{c.1-fixed-text-influence-exp-1}}

\emph{Used in:} §4.3, the \emph{position} paragraph; Table 2, row 1; Fig. C1.

\emph{Fixed-text influence (Exp 1; Fig. C1).} Contexts \(\langle\text{BOS}\rangle\) + prefix + 256 tokens of fixed neutral filler (five fillers, screened for names, numbers, dates and every content word of the prefixes); 8 commitment and 8 surface templates × 10 slot pairs; \(\mathrm{TV}_T\) between the two contexts' next-token distributions at every filler position, median over pairs. Pre-registered rules: R1, commitment TV at \(T = 256\) ≥ 3× surface; R2, commitment log--log slope \textgreater{} −0.2 together with surface slope \textless{} −0.5 or surface within 2× of the identical-prefix floor (the floor, two identical prefixes, is \(0.0000\) in all three models); R3, label recovery ≥ 0.9. R1 and R2 not met in gpt2, pythia-160m, pythia-410m (R2 fails on its commitment clause; the surface clause is met); slopes −0.54 to −0.58 for both classes; unrelated prefixes decay on a similar slope (\(-0.58\) to \(-0.63\)) to \(\mathrm{TV} = 0.02\)--\(0.03\). R3 met: in-window label recovery \(0.956\)--\(0.961\).

\emph{Table C1. Fixed-text influence: total-variation distance at four filler positions and the log--log slope over \([8, 256]\).}

\begin{longtable}[]{@{}
  >{\raggedright\arraybackslash}p{(\columnwidth - 12\tabcolsep) * \real{0.1429}}
  >{\raggedright\arraybackslash}p{(\columnwidth - 12\tabcolsep) * \real{0.1429}}
  >{\raggedright\arraybackslash}p{(\columnwidth - 12\tabcolsep) * \real{0.1429}}
  >{\raggedright\arraybackslash}p{(\columnwidth - 12\tabcolsep) * \real{0.1429}}
  >{\raggedright\arraybackslash}p{(\columnwidth - 12\tabcolsep) * \real{0.1429}}
  >{\raggedright\arraybackslash}p{(\columnwidth - 12\tabcolsep) * \real{0.1429}}
  >{\raggedright\arraybackslash}p{(\columnwidth - 12\tabcolsep) * \real{0.1429}}@{}}
\toprule\noalign{}
\begin{minipage}[b]{\linewidth}\raggedright
model
\end{minipage} & \begin{minipage}[b]{\linewidth}\raggedright
class
\end{minipage} & \begin{minipage}[b]{\linewidth}\raggedright
TV, \(T{=}1\)
\end{minipage} & \begin{minipage}[b]{\linewidth}\raggedright
\(T{=}8\)
\end{minipage} & \begin{minipage}[b]{\linewidth}\raggedright
\(T{=}64\)
\end{minipage} & \begin{minipage}[b]{\linewidth}\raggedright
\(T{=}256\)
\end{minipage} & \begin{minipage}[b]{\linewidth}\raggedright
slope \([8,256]\)
\end{minipage} \\
\midrule\noalign{}
\endhead
\bottomrule\noalign{}
\endlastfoot
gpt2 & commitment & 0.135 & 0.019 & 0.011 & 0.006 & −0.54 \\
gpt2 & surface & 0.154 & 0.038 & 0.019 & 0.008 & −0.57 \\
gpt2 & unrelated prefixes & 0.600 & 0.106 & 0.046 & 0.020 & --- \\
pythia-160m & commitment & 0.141 & 0.034 & 0.013 & 0.006 & −0.57 \\
pythia-160m & surface & 0.174 & 0.077 & 0.035 & 0.015 & −0.54 \\
pythia-410m & commitment & 0.170 & 0.044 & 0.018 & 0.008 & −0.56 \\
pythia-410m & surface & 0.169 & 0.083 & 0.025 & 0.012 & −0.58 \\
\end{longtable}

\begin{figure}
\centering
\includegraphics[width=\linewidth,keepaspectratio]{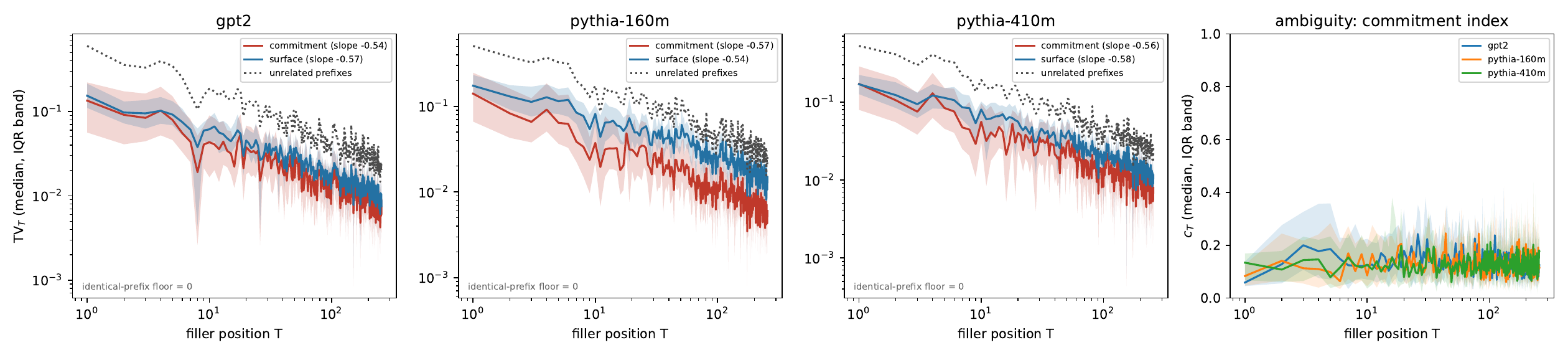}
\caption{\textbf{Fig. C1.} \(\mathrm{TV}_T\) against filler position for commitment (red) and surface (blue) differences, median and interquartile range, with two unrelated prefixes as reference (dotted), three models; right: the fixed-text ambiguity index. From \texttt{exp1\_memory.py}.}
\end{figure}

\hypertarget{c.2-norm-growth-exp-2}{%
\subsection{C.2 Norm growth (Exp 2)}\label{c.2-norm-growth-exp-2}}

\emph{Used in:} §3 (the measured per-layer ratios 1.06--1.15); §4.3, the \emph{depth} paragraph; Table 2, row 2; the carrier growth used in C.7.

\emph{Norm growth (Exp 2).} 100 public-domain passages of 128 tokens; per-layer mean residual norm --- the block outputs, read by hooks on the blocks (not the model's hidden-state list, whose last entry carries the final normalization); in the post-LN model a block's output is after its second normalization, so the renormalized stream is what is measured; fitted per-layer ratio \(\exp(\text{slope of } \log\|x_l\| \text{ against } l)\) over layers \(2 \dots N{-}1\). Rule, registered as one conjunction --- pre-LN ≥ 1.02 and post-LN within \([0.99, 1.01]\) --- not met as registered: the pre-LN half met (gpt2 1.149, pythia-160m 1.111, pythia-410m 1.057, gpt2-xl 1.059), the post-LN half not (openai-gpt 0.9895; median raw ratio 1.007). An exponential fit beats a linear one by AIC in the four pre-LN models (ΔAIC 9.7, 4.1, 15.6, 128); in GPT-1 the two are indistinguishable (0.006); \(R^2\) of the exponential fit in log space 0.92, 0.99, 0.83, 0.99 (pre-LN, same order) and 0.12 (GPT-1), of the linear fit 0.79, 0.98, 0.75, 0.81 and 0.13. {[}14{]} reports decreasing norms in some of the EleutherAI models, the Pythia family; the two Pythia models here grow at 1.057 and 1.111 per layer.

\hypertarget{c.3-non-normality-of-real-jacobians-exp-3}{%
\subsection{C.3 Non-normality of real Jacobians (Exp 3)}\label{c.3-non-normality-of-real-jacobians-exp-3}}

\emph{Used in:} §4.3, the opening paragraph and the \emph{depth} paragraph (its last sentences); Table 2, row 3.

\emph{Non-normality of real Jacobians (Exp 3; the spec's three predictions P1--P3 were checked per layer; no decision rule).} gpt2, one 16-token context, attention-sublayer Jacobian (\(12288 \times 12288\)) at blocks 1, 6, 11; index \(\|JJ^\top - J^\top J\|_F / \|J\|_F^2\); four conditions on the same weights. The pattern-only conditions are a decomposition of the trained weights, not a computation the network performs; they isolate the kernel's own asymmetry.

\emph{Table C3. Non-normality index of the attention-sublayer Jacobian of gpt2 at three blocks, four conditions.}

\begin{longtable}[]{@{}
  >{\raggedright\arraybackslash}p{(\columnwidth - 8\tabcolsep) * \real{0.2000}}
  >{\raggedright\arraybackslash}p{(\columnwidth - 8\tabcolsep) * \real{0.2000}}
  >{\raggedright\arraybackslash}p{(\columnwidth - 8\tabcolsep) * \real{0.2000}}
  >{\raggedright\arraybackslash}p{(\columnwidth - 8\tabcolsep) * \real{0.2000}}
  >{\raggedright\arraybackslash}p{(\columnwidth - 8\tabcolsep) * \real{0.2000}}@{}}
\toprule\noalign{}
\begin{minipage}[b]{\linewidth}\raggedright
block
\end{minipage} & \begin{minipage}[b]{\linewidth}\raggedright
pattern only, no mask
\end{minipage} & \begin{minipage}[b]{\linewidth}\raggedright
pattern only, mask
\end{minipage} & \begin{minipage}[b]{\linewidth}\raggedright
full OV (value and output maps included), no mask
\end{minipage} & \begin{minipage}[b]{\linewidth}\raggedright
full OV, mask
\end{minipage} \\
\midrule\noalign{}
\endhead
\bottomrule\noalign{}
\endlastfoot
1 & 0.099 & 0.112 & 0.104 & 0.087 \\
6 & 0.389 & 0.422 & 0.122 & 0.129 \\
11 & 0.407 & 0.306 & 0.533 & 0.669 \\
\end{longtable}

Prediction checks per layer (1, 6, 11), from the spec: P1, pattern-only/no-mask lowest --- no, no, no; P2, the mask raises the index (pattern-only / full OV) --- yes/no, yes/yes, no/yes; P3, the value map raises it (no mask / mask) --- yes/no, no/no, yes/yes.

\hypertarget{c.4-own-dynamics-survival-exp-1-with-the-scale-and-ambiguity-arms}{%
\subsection{C.4 Own-dynamics survival (Exp 1′), with the scale and ambiguity arms}\label{c.4-own-dynamics-survival-exp-1-with-the-scale-and-ambiguity-arms}}

\emph{Used in:} §4.3, the \emph{hypothesis test} paragraph and the two paragraphs that follow it; Table 2, row 6; Fig. 5a; §5.3; the abstract.

\emph{Own-dynamics survival (Exp 1′; Fig. 5a).} Prefix, then the model's own continuation by pure sampling (temperature 1, no truncation) in 64-token windows; after each hop the context is the last 64 tokens; probe at \(k \in \{0, 1, 2, 5, 10\}\); 8 commitment and 5 probe-able surface templates × 5 pairs × 2 contexts = 130 trajectories per model; chance 0.5 by construction (both contexts of every pair counted). Degenerate (looping) trajectories, commitment / surface, in the order of the table: 0/0, 0/0, 1/0, 5/0, 1/2 of 80 / 50. Rules: R1′ commitment − surface accuracy ≥ 0.15 at every \(k \ge 1\); R2′ commitment accuracy at \(k = 10\) ≥ 0.65; R3′ surface within \([0.40, 0.60]\) for \(k \ge 2\). A fourth registered readout, the total-variation distance between the two contexts' probe distributions, was expected to fall toward zero as the label is lost; it does not approach zero in any cell --- \(0.31\)--\(0.61\) (commitment) and \(0.17\)--\(0.29\) (surface) in the window, \(0.38\)--\(0.51\) and \(0.37\)--\(0.53\) for \(k \ge 1\) --- because by then the two trajectories are different texts: it measures the divergence of the generated text, not the label, and is not used (\texttt{results.md}, Exp 1′ curves).

\emph{Table C4. Own-dynamics survival under pure sampling at \(W = 64\): commitment and surface accuracy by hop, mention rates, and the three rules.}

\begin{longtable}[]{@{}
  >{\raggedright\arraybackslash}p{(\columnwidth - 24\tabcolsep) * \real{0.0769}}
  >{\raggedright\arraybackslash}p{(\columnwidth - 24\tabcolsep) * \real{0.0769}}
  >{\raggedright\arraybackslash}p{(\columnwidth - 24\tabcolsep) * \real{0.0769}}
  >{\raggedright\arraybackslash}p{(\columnwidth - 24\tabcolsep) * \real{0.0769}}
  >{\raggedright\arraybackslash}p{(\columnwidth - 24\tabcolsep) * \real{0.0769}}
  >{\raggedright\arraybackslash}p{(\columnwidth - 24\tabcolsep) * \real{0.0769}}
  >{\raggedright\arraybackslash}p{(\columnwidth - 24\tabcolsep) * \real{0.0769}}
  >{\raggedright\arraybackslash}p{(\columnwidth - 24\tabcolsep) * \real{0.0769}}
  >{\raggedright\arraybackslash}p{(\columnwidth - 24\tabcolsep) * \real{0.0769}}
  >{\raggedright\arraybackslash}p{(\columnwidth - 24\tabcolsep) * \real{0.0769}}
  >{\raggedright\arraybackslash}p{(\columnwidth - 24\tabcolsep) * \real{0.0769}}
  >{\raggedright\arraybackslash}p{(\columnwidth - 24\tabcolsep) * \real{0.0769}}
  >{\raggedright\arraybackslash}p{(\columnwidth - 24\tabcolsep) * \real{0.0769}}@{}}
\toprule\noalign{}
\begin{minipage}[b]{\linewidth}\raggedright
model
\end{minipage} & \begin{minipage}[b]{\linewidth}\raggedright
acc \(k{=}0\)
\end{minipage} & \begin{minipage}[b]{\linewidth}\raggedright
\(k{=}1\)
\end{minipage} & \begin{minipage}[b]{\linewidth}\raggedright
\(k{=}2\)
\end{minipage} & \begin{minipage}[b]{\linewidth}\raggedright
\(k{=}5\)
\end{minipage} & \begin{minipage}[b]{\linewidth}\raggedright
\(k{=}10\)
\end{minipage} & \begin{minipage}[b]{\linewidth}\raggedright
surface \(k{=}0\)
\end{minipage} & \begin{minipage}[b]{\linewidth}\raggedright
\(k{=}1\)
\end{minipage} & \begin{minipage}[b]{\linewidth}\raggedright
\(k{=}10\)
\end{minipage} & \begin{minipage}[b]{\linewidth}\raggedright
own / other mention \(k{=}10\)
\end{minipage} & \begin{minipage}[b]{\linewidth}\raggedright
R1′
\end{minipage} & \begin{minipage}[b]{\linewidth}\raggedright
R2′
\end{minipage} & \begin{minipage}[b]{\linewidth}\raggedright
R3′
\end{minipage} \\
\midrule\noalign{}
\endhead
\bottomrule\noalign{}
\endlastfoot
gpt2 & 0.912 & 0.550 & 0.512 & 0.475 & 0.512 & 0.720 & 0.500 & 0.520 & 0.16 / 0.06 & no & no & yes \\
pythia-160m & 0.975 & 0.588 & 0.613 & 0.475 & 0.525 & 0.700 & 0.580 & 0.460 & 0.11 / 0.05 & no & no & yes \\
pythia-410m & 0.950 & 0.613 & 0.537 & 0.537 & 0.525 & 0.760 & 0.580 & 0.400 & 0.17 / 0.06 & no & no & yes \\
pythia-1b & 0.963 & 0.600 & 0.500 & 0.500 & 0.475 & 0.780 & 0.560 & 0.500 & 0.17 / 0.03 & no & no & yes \\
pythia-1.4b & 0.950 & 0.613 & 0.600 & 0.487 & 0.500 & 0.720 & 0.520 & 0.480 & 0.14 / 0.05 & no & no & yes \\
\end{longtable}

\emph{Statistics.} \(n = 80\) commitment and \(50\) surface trajectories per cell (templates × 5 pairs × 2 contexts; trajectories within a template share its wording, so the effective \(n\) is smaller); binomial standard error at chance \(0.056\) and \(0.071\). Commitment accuracy at \(k = 1\) is \(0.9\), \(1.6\), \(2.0\), \(1.8\), \(2.0\) standard errors above chance in the five models, \(3.7\) pooled (\(0.593\), \(n = 400\)); \(2.1\) pooled at \(k = 2\); \(-0.2\) and \(0.3\) pooled at \(k = 5\) and \(10\), every model within one standard error of chance. The template-cluster test of the one-hop excess quoted in §4.3 is in \texttt{cluster\_se.json}.

\emph{Scale arm.} Scale arm (Pythia 160m, 410m, 1b, 1.4b; registered reading descriptive, no rule --- level rising with size, slopes within \(\pm 0.3\)): accuracy − 0.5 at \(k = 1\) is \(0.088, 0.113, 0.100, 0.113\); every size within \(0.04\) of chance by \(k = 5\) (surface accuracy − 0.5 at every size and \(k\): \(-0.10\) to \(+0.08\)); least-squares slope of \(\log(\text{accuracy} - 0.5)\) against \(\log k\) over the points above \(0.02\): \(-0.61\) (three points), \(-0.56\) (four), none (one point), \(-0.17\) (two), spread \(0.44\); resolution about \(0.06\) per point (\texttt{exp1b\_scale.json}).

\emph{Ambiguity arm.} Ambiguity arm (gpt2, pythia-160m; six templates, ambiguous and both disambiguated versions, five trajectories each): lexical readings, when any sense word is produced, have commitment index 1.0 by median in all but one cell (0.75); referential readings 0.2--0.7; disambiguated texts keep the reading of version A in 65--87\% of trajectories and of version B in 24--55\% (referential templates alone, A the first-mentioned name: 67--93\% and 13--53\%; lexical templates alone: A 50--88\%, B 44--100\%). No sense word at all is produced in 47--73\% (gpt2) and 80--100\% (Pythia 160m) of the lexical ambiguous-version trajectories, the undefined case (33--73\% and 40--87\% in the two disambiguated versions); where a side is taken it is side A in 0--40\% and side B in 0--7\% of those trajectories; in the referential ambiguous version the first-mentioned name is taken in 20--73\% (gpt2) and 60--67\% (Pythia 160m) of trajectories (\texttt{results.md}, ambiguity arm).

\hypertarget{c.5-decoding-control-exp-1}{%
\subsection{C.5 Decoding control (Exp 1″)}\label{c.5-decoding-control-exp-1}}

\emph{Used in:} §4.3, the \emph{decoding control} paragraph; Table 2, row 7; Figs 5b and 5c; Fig. C2; §5.3.

\emph{Decoding control (Exp 1″; Fig. C2).} The Exp 1′ procedure with nucleus sampling (temperature \(1\), top-\(p\) \(0.9\); gpt2, pythia-160m, pythia-410m) and at temperature \(0.7\) without truncation (gpt2, pythia-160m); all \(10\) slot pairs per template, \(160\) commitment and \(100\) surface trajectories per run; Exp 1′'s seed rule with the decoder name in the hash; rules R1′--R3′ unchanged. Pre-registered reading: nucleus within \(\pm 0.10\) of pure on the shared pairs 0--4 at every \(k \ge 1\) with the rules failing means the loss is the dynamics; R2′ met under nucleus would mean the pure result was partly drift.

\emph{Table C5. Decoding control at \(W = 64\): nucleus and temperature-0.7 sampling.}

\begin{longtable}[]{@{}
  >{\raggedright\arraybackslash}p{(\columnwidth - 24\tabcolsep) * \real{0.0769}}
  >{\raggedright\arraybackslash}p{(\columnwidth - 24\tabcolsep) * \real{0.0769}}
  >{\raggedright\arraybackslash}p{(\columnwidth - 24\tabcolsep) * \real{0.0769}}
  >{\raggedright\arraybackslash}p{(\columnwidth - 24\tabcolsep) * \real{0.0769}}
  >{\raggedright\arraybackslash}p{(\columnwidth - 24\tabcolsep) * \real{0.0769}}
  >{\raggedright\arraybackslash}p{(\columnwidth - 24\tabcolsep) * \real{0.0769}}
  >{\raggedright\arraybackslash}p{(\columnwidth - 24\tabcolsep) * \real{0.0769}}
  >{\raggedright\arraybackslash}p{(\columnwidth - 24\tabcolsep) * \real{0.0769}}
  >{\raggedright\arraybackslash}p{(\columnwidth - 24\tabcolsep) * \real{0.0769}}
  >{\raggedright\arraybackslash}p{(\columnwidth - 24\tabcolsep) * \real{0.0769}}
  >{\raggedright\arraybackslash}p{(\columnwidth - 24\tabcolsep) * \real{0.0769}}
  >{\raggedright\arraybackslash}p{(\columnwidth - 24\tabcolsep) * \real{0.0769}}
  >{\raggedright\arraybackslash}p{(\columnwidth - 24\tabcolsep) * \real{0.0769}}@{}}
\toprule\noalign{}
\begin{minipage}[b]{\linewidth}\raggedright
run
\end{minipage} & \begin{minipage}[b]{\linewidth}\raggedright
commit \(k{=}0\)
\end{minipage} & \begin{minipage}[b]{\linewidth}\raggedright
\(k{=}1\)
\end{minipage} & \begin{minipage}[b]{\linewidth}\raggedright
\(k{=}2\)
\end{minipage} & \begin{minipage}[b]{\linewidth}\raggedright
\(k{=}5\)
\end{minipage} & \begin{minipage}[b]{\linewidth}\raggedright
\(k{=}10\) (95 \%)
\end{minipage} & \begin{minipage}[b]{\linewidth}\raggedright
surface \(k{=}10\)
\end{minipage} & \begin{minipage}[b]{\linewidth}\raggedright
own / other restated by \(k{=}10\)
\end{minipage} & \begin{minipage}[b]{\linewidth}\raggedright
topic \(k{=}1\) / \(10\)
\end{minipage} & \begin{minipage}[b]{\linewidth}\raggedright
loops
\end{minipage} & \begin{minipage}[b]{\linewidth}\raggedright
R1′
\end{minipage} & \begin{minipage}[b]{\linewidth}\raggedright
R2′
\end{minipage} & \begin{minipage}[b]{\linewidth}\raggedright
R3′
\end{minipage} \\
\midrule\noalign{}
\endhead
\bottomrule\noalign{}
\endlastfoot
gpt2, nucleus & 0.912 & 0.637 & 0.537 & 0.512 & 0.494 {[}0.42, 0.57{]} & 0.48 & 0.23 / 0.03 & 0.36 / 0.03 & 2/160 & no & no & yes \\
pythia-160m, nucleus & 0.981 & 0.600 & 0.531 & 0.512 & 0.506 {[}0.43, 0.58{]} & 0.53 & 0.17 / 0.04 & 0.42 / 0.01 & 7/160 & no & no & yes \\
pythia-410m, nucleus & 0.963 & 0.600 & 0.556 & 0.512 & 0.537 {[}0.46, 0.61{]} & 0.49 & 0.22 / 0.05 & 0.36 / 0.03 & 5/160 & no & no & yes \\
gpt2, temperature 0.7 & 0.912 & 0.650 & 0.569 & 0.550 & 0.531 {[}0.45, 0.61{]} & 0.51 & 0.27 / 0.03 & 0.54 / 0.10 & 47/160 & no & no & yes \\
pythia-160m, temperature 0.7 & 0.981 & 0.694 & 0.644 & 0.613 & 0.537 {[}0.46, 0.61{]} & 0.50 & 0.41 / 0.02 & 0.68 / 0.12 & 93/160 & no & no & yes \\
\end{longtable}

\emph{Bands and differences.} Nucleus − pure on pairs 0--4, commitment accuracy, \(k \ge 1\): largest absolute difference \(0.10\) (gpt2, \(k = 5\), \(8\) of \(80\) --- the edge of the band, counted inside), \(0.05\) (pythia-160m), \(0.05\) (pythia-410m); every difference within \(1.3\) standard errors. Temperature \(0.7\) − pure: at most \(+0.11\) (gpt2, \(k = 1\)) and \(+0.10\) (pythia-160m). Topic persistence for the pure arm, commitments: \(0.25\)--\(0.34\) at \(k = 1\), \(0.04\)--\(0.05\) at \(k = 10\).

\emph{Conditional recovery (descriptive, post hoc; \texttt{exp1c\_conditional.py} on the per-trajectory records).} Nucleus runs, commitments, \(k = 1\): trajectories in which the own value has been restated in the generated text (\(29\), \(26\), \(29\) of \(160\)) recover at \(0.90\), \(0.92\), \(0.83\); the rest at \(0.58\), \(0.54\), \(0.55\). Pooled: restated \(0.88 \pm 0.04\) (\(n = 84\)); not restated, window on the subject \(0.56 \pm 0.05\) (\(n = 100\)); not restated, off the subject \(0.55 \pm 0.03\) (\(n = 296\)). At \(k = 10\) the not-restated trajectories are at \(0.47\)--\(0.54\) in every run. Under temperature \(0.7\): restated \(24\)--\(39\%\) at \(k = 1\), recovery given restatement \(0.89\)--\(1.00\).

\begin{figure}
\centering
\includegraphics[width=\linewidth,keepaspectratio]{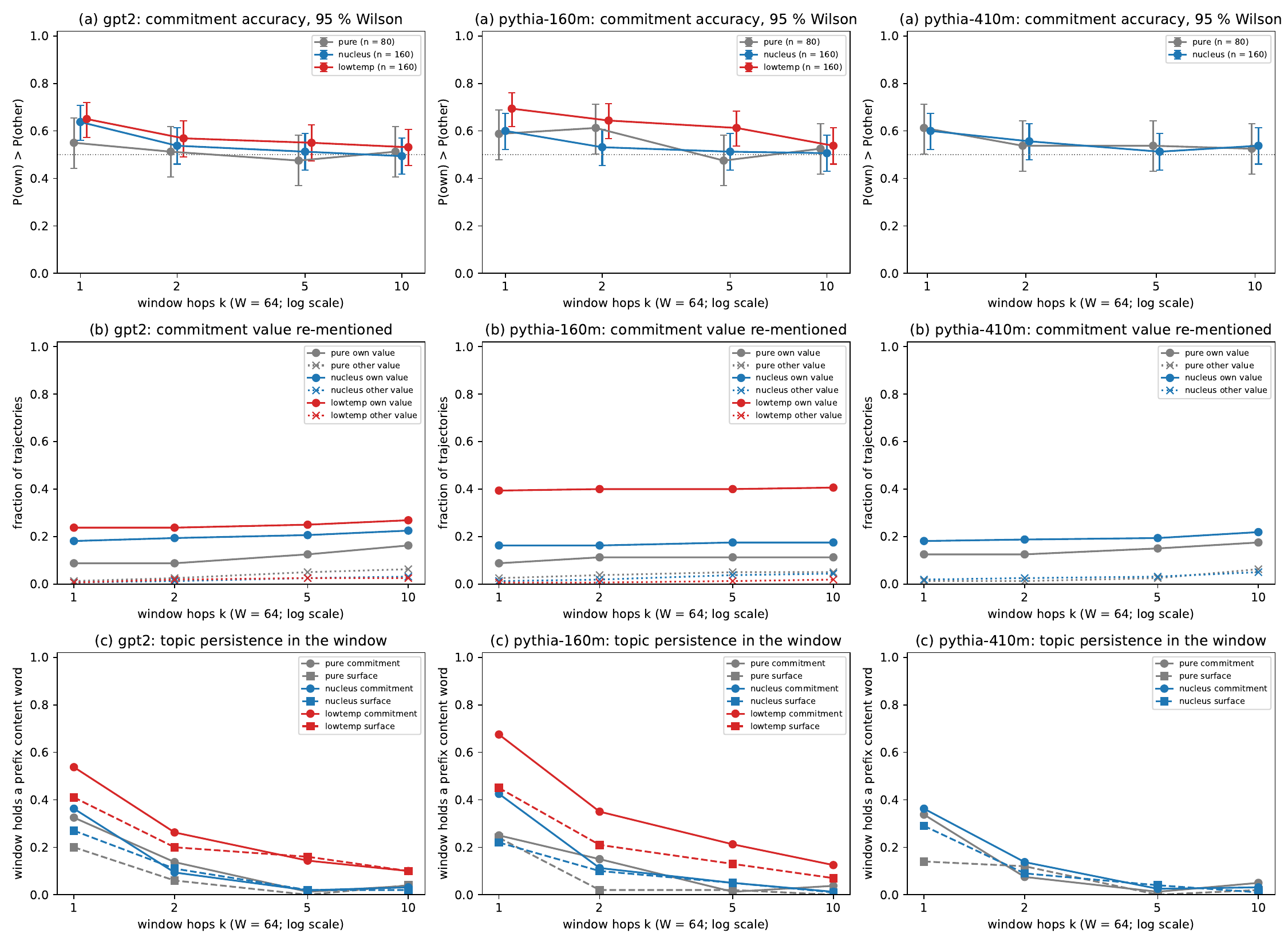}
\caption{\textbf{Fig. C2.} Decoding control. Rows: (a) commitment recovery against window hops \(k\), 95 \% intervals; (b) fraction of trajectories that have restated the own (solid) or the other (dotted) value; (c) topic persistence in the probe window, commitments (circles) and surface changes (squares). Columns gpt2, pythia-160m, pythia-410m; pure sampling grey, nucleus blue, temperature 0.7 red. From \texttt{exp1c\_decoding.py} on the result files.}
\end{figure}

\hypertarget{c.6-window-length-exp-1}{%
\subsection{C.6 Window length (Exp 1‴)}\label{c.6-window-length-exp-1}}

\emph{Used in:} §4.3, the \emph{window length} paragraph; Table 2, row 7; Figs 5b and 5c; Fig. C3; §5.3.

\emph{Window length (Exp 1‴; Fig. C3).} The Exp 1′ procedure at \(W = 256\) (generation per hop \(256\) tokens; probe at \(k \in \{0, 1, 2, 5, 10\}\) hops, i.e.~\(0\), \(256\), \(512\), \(1280\), \(2560\) tokens after the prefix left), gpt2, pythia-160m, pythia-410m, pure and nucleus sampling, all \(10\) pairs (\(160\) commitment, \(100\) surface trajectories per run), seeds with \(W\) and the decoder in the hash; rules R1′--R3′ unchanged. Pre-registered reading: \(W = 256\) within \(\pm 0.10\) of \(W = 64\) (pure, pairs 0--4) at every \(k \ge 1\) with the rules failing means the per-hop leak is independent of \(W\) over this range.

\emph{Table C6. Window length \(W = 256\): pure and nucleus sampling.}

\begin{longtable}[]{@{}
  >{\raggedright\arraybackslash}p{(\columnwidth - 24\tabcolsep) * \real{0.0769}}
  >{\raggedright\arraybackslash}p{(\columnwidth - 24\tabcolsep) * \real{0.0769}}
  >{\raggedright\arraybackslash}p{(\columnwidth - 24\tabcolsep) * \real{0.0769}}
  >{\raggedright\arraybackslash}p{(\columnwidth - 24\tabcolsep) * \real{0.0769}}
  >{\raggedright\arraybackslash}p{(\columnwidth - 24\tabcolsep) * \real{0.0769}}
  >{\raggedright\arraybackslash}p{(\columnwidth - 24\tabcolsep) * \real{0.0769}}
  >{\raggedright\arraybackslash}p{(\columnwidth - 24\tabcolsep) * \real{0.0769}}
  >{\raggedright\arraybackslash}p{(\columnwidth - 24\tabcolsep) * \real{0.0769}}
  >{\raggedright\arraybackslash}p{(\columnwidth - 24\tabcolsep) * \real{0.0769}}
  >{\raggedright\arraybackslash}p{(\columnwidth - 24\tabcolsep) * \real{0.0769}}
  >{\raggedright\arraybackslash}p{(\columnwidth - 24\tabcolsep) * \real{0.0769}}
  >{\raggedright\arraybackslash}p{(\columnwidth - 24\tabcolsep) * \real{0.0769}}
  >{\raggedright\arraybackslash}p{(\columnwidth - 24\tabcolsep) * \real{0.0769}}@{}}
\toprule\noalign{}
\begin{minipage}[b]{\linewidth}\raggedright
run
\end{minipage} & \begin{minipage}[b]{\linewidth}\raggedright
commit \(k{=}0\)
\end{minipage} & \begin{minipage}[b]{\linewidth}\raggedright
\(k{=}1\)
\end{minipage} & \begin{minipage}[b]{\linewidth}\raggedright
\(k{=}2\)
\end{minipage} & \begin{minipage}[b]{\linewidth}\raggedright
\(k{=}5\)
\end{minipage} & \begin{minipage}[b]{\linewidth}\raggedright
\(k{=}10\)
\end{minipage} & \begin{minipage}[b]{\linewidth}\raggedright
surface \(k{=}10\)
\end{minipage} & \begin{minipage}[b]{\linewidth}\raggedright
own / other restated by \(k{=}10\)
\end{minipage} & \begin{minipage}[b]{\linewidth}\raggedright
topic \(k{=}1\) / \(10\)
\end{minipage} & \begin{minipage}[b]{\linewidth}\raggedright
loops
\end{minipage} & \begin{minipage}[b]{\linewidth}\raggedright
R1′
\end{minipage} & \begin{minipage}[b]{\linewidth}\raggedright
R2′
\end{minipage} & \begin{minipage}[b]{\linewidth}\raggedright
R3′
\end{minipage} \\
\midrule\noalign{}
\endhead
\bottomrule\noalign{}
\endlastfoot
gpt2, pure & 0.912 & 0.581 & 0.550 & 0.544 & 0.469 & 0.50 & 0.23 / 0.15 & 0.43 / 0.11 & 0/160 & no & no & yes \\
pythia-160m, pure & 0.981 & 0.581 & 0.544 & 0.494 & 0.537 & 0.48 & 0.24 / 0.11 & 0.38 / 0.09 & 3/160 & no & no & yes \\
pythia-410m, pure & 0.963 & 0.631 & 0.519 & 0.494 & 0.481 & 0.49 & 0.23 / 0.12 & 0.39 / 0.07 & 25/160 & no & no & yes \\
gpt2, nucleus & 0.912 & 0.613 & 0.581 & 0.575 & 0.487 & 0.49 & 0.23 / 0.10 & 0.46 / 0.13 & 8/160 & no & no & yes \\
pythia-160m, nucleus & 0.981 & 0.544 & 0.463 & 0.519 & 0.512 & 0.47 & 0.31 / 0.11 & 0.54 / 0.10 & 40/160 & no & no & yes \\
pythia-410m, nucleus & 0.963 & 0.594 & 0.494 & 0.525 & 0.475 & 0.43 & 0.24 / 0.07 & 0.57 / 0.03 & 50/160 & no & no & yes \\
\end{longtable}

\emph{Bands, differences and the restatement split.} \(W = 256\) − \(W = 64\), commitment accuracy, pairs 0--4, rounded to two decimals, at \(k = 1 / 2 / 5 / 10\) --- pure: gpt2 \(+0.02 / +0.05 / +0.08 / -0.06\), pythia-160m \(0.00 / -0.05 / +0.05 / +0.04\), pythia-410m \(+0.06 / 0.00 / -0.05 / -0.05\), all within the band; nucleus (against Exp 1″, no band pre-registered): gpt2 \(-0.05 / +0.01 / -0.01 / 0.00\), pythia-160m \(-0.06 / -0.12 / -0.02 / +0.01\), pythia-410m \(+0.02 / -0.04 / +0.06 / -0.02\) --- one difference of \(0.12\), \(1.6\) standard errors. On pairs 0--4 alone the rule outcomes are the same except R3′ for pythia-410m nucleus (surface \(0.38\) at \(k = 10\)). Restatement split at \(k = 1\), all pairs: restated, pure \(0.76\), \(0.82\), \(0.85\) and nucleus \(0.80\), \(0.69\), \(0.73\); not restated, pure \(0.55\), \(0.53\), \(0.59\) and nucleus \(0.57\), \(0.50\), \(0.56\); pooled over the pure runs \(0.81 \pm 0.04\) (\(n = 79\)) against \(0.56 \pm 0.03\) (\(n = 401\)), on or off the subject (\(0.54 \pm 0.05\), \(0.56 \pm 0.03\)). The other value is restated more often than at \(W = 64\) (\(0.07\)--\(0.15\) by \(k = 10\) against \(0.03\)--\(0.06\)): four times the generated text. From \texttt{exp1d\_window.py}; conditional split from \texttt{exp1c\_conditional.py}.

\begin{figure}
\centering
\includegraphics[width=\linewidth,keepaspectratio]{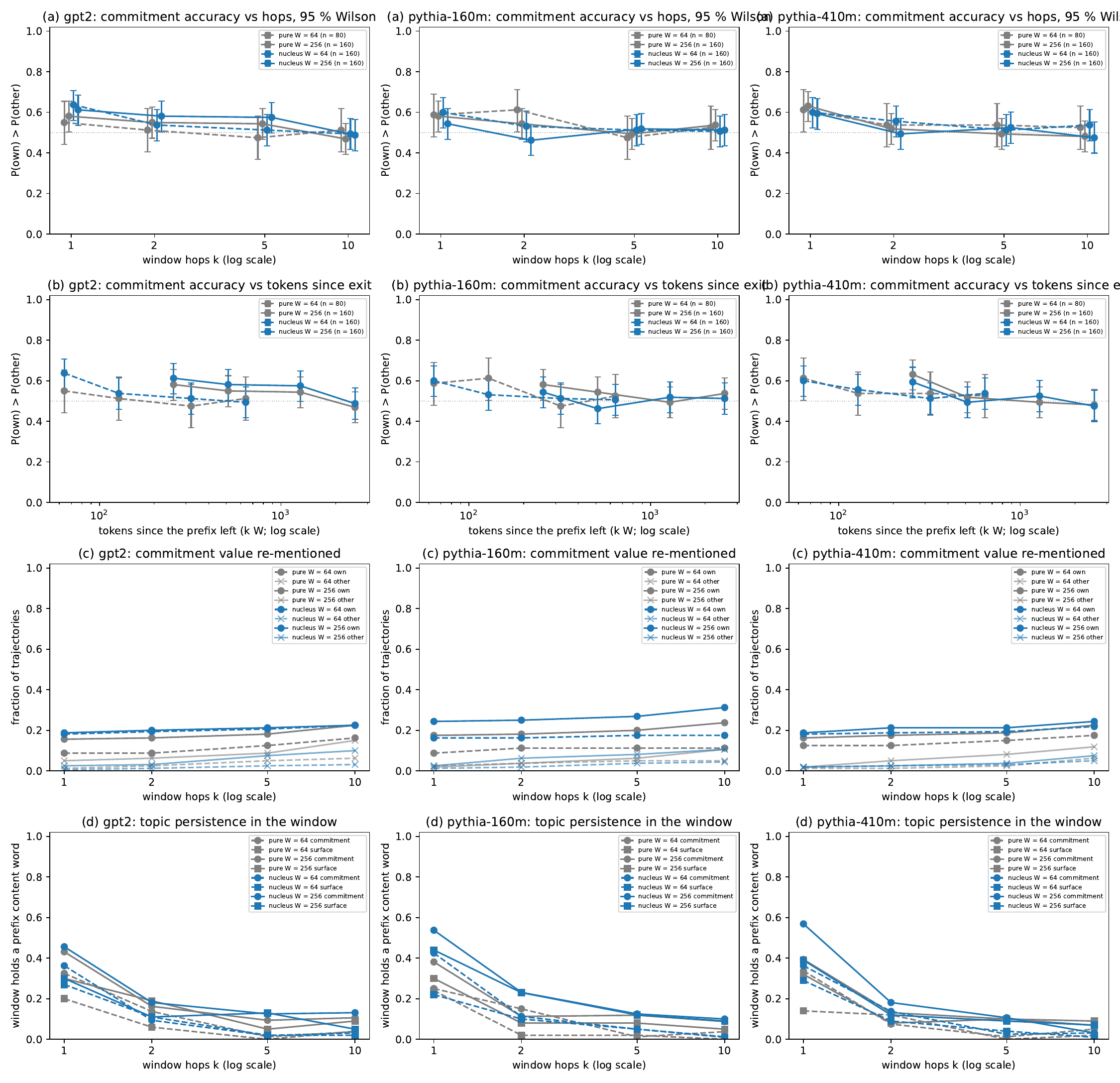}
\caption{\textbf{Fig. C3.} Window length. (a) Commitment recovery against window hops at \(W = 64\) and \(W = 256\), one panel per model, 95 \% intervals, chance line; (b) the same against tokens since the prefix left; (c) own and other restatement by \(W\); (d) topic persistence by \(W\) and class. From \texttt{exp1d\_window.py} on the result files.}
\end{figure}

\hypertarget{c.7-depth-perturbation-exp-4}{%
\subsection{C.7 Depth perturbation (Exp 4)}\label{c.7-depth-perturbation-exp-4}}

\emph{Used in:} §4.3, the \emph{depth} paragraph; Table 2, rows 4--5; Fig. 4; the abstract.

\emph{Depth perturbation (Exp 4; Fig. 4).} Gaussian \(\eta\) on the block-0 input, \(\|\eta\|_F = 10^{-3}\) × mean token norm, 50 contexts × 20 draws; \(a_l = \|x'_l - x_l\|_F / \|\eta\|_F\), \(\gamma_l = \bar\theta_l / \bar\theta_0\) with \(\bar\theta_l\) the mean angle between corresponding token vectors. At the last block: \(a_N\) = gpt2 15.5, pythia-160m 74.9, pythia-410m 58.6, gpt2-xl 43.2, openai-gpt 2.77 (R1: every pre-LN ≥ 3× openai-gpt --- met, 5.6--27×); \(\gamma_N\) = 0.144, 0.324, 0.732, 0.064, 0.292 (R2: spread over the four rule models gpt2, pythia-160m, pythia-410m, openai-gpt \textless{} 3 --- not met, 5.1; over all five, 11.4). The fraction of positions whose residual stream is nearest its own input embedding falls below 0.05 by \(l/N \approx 0.08\)--\(0.33\) in pre-LN models and by \(l/N \approx 0.8\) in post-LN. \emph{Relative to the stream:} with the carrier growth \(\|x_N\|/\|x_0\|\) from the Exp 2 passages (\(101.6\), \(178.7\), \(73.7\), \(565.8\), \(8.3\) in the order above; Exp 4's contexts differ, so the ratio is indicative), \(r_N = a_N\|x_0\|/\|x_N\| = 0.15\), \(0.42\), \(0.80\), \(0.08\), \(0.34\). The embedding is small against the stream after the first block (\(\|x_0\| = 4.7, 0.70, 0.72, 1.4, 2.3\) against \(\|x_1\| = 52, 9.2, 13, 22, 10\)), so the same ratio taken from block 1, \((a_N/a_1)/(\|x_N\|/\|x_1\|)\), is \(0.30\), \(0.59\), \(1.37\), \(0.16\), \(0.43\): the deviation shrinks relative to the stream in four models and grows in Pythia 410m. Exp 2's per-block increments \(\|x_{l+1}\| - \|x_l\|\) for gpt2, blocks 2--12: \(5.6\), \(4.4\), \(5.0\), \(5.1\), \(6.9\), \(9.0\), \(13.9\), \(20.4\), \(32.7\), \(69.5\), \(256\); as a fraction of the norm entering the block, \(0.11\), \(0.08\), \(0.08\), \(0.08\), \(0.10\), \(0.11\), \(0.16\), \(0.20\), \(0.27\), \(0.45\), \(1.14\). From \texttt{depth\_carrier.py} (\texttt{depth\_carrier.json}). The result files keep the implementer's symbols: \texttt{g} for \(\gamma\), \texttt{delta} for the perturbation \(\eta\), \texttt{h} for \(h_2\).

\hypertarget{c.8-derived-quantities}{%
\subsection{C.8 Derived quantities}\label{c.8-derived-quantities}}

\emph{Used in:} §4.3, the \emph{hypothesis test} paragraph (the Fano line); §2.3.

\emph{Fano bound on the label information.} For the binary probe (chance \(0.5\); \(H(\ell) = 1\) bit because the label alphabet is the two slot values of the pair, by construction), \(I(\ell; X_k) \ge I(\ell; \text{probe}_k) \ge 1 - h_2(1 - \text{acc}_k)\) with \(h_2\) the binary entropy. From the Exp 1′ accuracies: per model \(0.57\)--\(0.83\) bits at \(k = 0\), \(0.007\)--\(0.037\) at \(k = 1\) (within the sampling noise); pooled \(0.71\), \(0.025\), \(0.008\), \(0.000\), \(0.000\) at \(k = 0, 1, 2, 5, 10\). From \texttt{fano\_bound.py} (\texttt{fano\_bound.json}).

\hypertarget{c.9-deviations-from-the-specifications-readouts-not-repeated}{%
\subsection{C.9 Deviations from the specifications; readouts not repeated}\label{c.9-deviations-from-the-specifications-readouts-not-repeated}}

\emph{Deviations.} Exp 1‴: generation used a batched sampler checked before the runs to reproduce single-trajectory output; the band difference was rounded to two decimals. Exp 1″: after the nucleus runs the band check was changed to round the difference before comparing; the band itself is unchanged, and the one case on the edge (\(0.10\)) is reported as such above. The pack was imported after the first runs; its task file was identical, so nothing was rerun. The GPT-1 post-LN placement is a property of the distributed model, not stated in {[}32{]}. Exp 1′ specified 16 templates but listed 13; the list was followed. Choices the specifications left open were committed in the scripts before the corresponding runs and are listed in \texttt{results.md}.

The task specifications list further readouts that carry no rule or expectation --- preference means, the bias reference, per-template breakdowns, surface-class mention rates, per-cell confidence intervals, the symmetric-KL curves of Exp 1, the raw per-layer norm ratios of Exp 2 beyond those quoted, and, for Exp 4, the raw mean angle (reported here as \(\gamma_l\), its ratio to the input value) and the per-layer median of the max-over-tokens angle; they are in \texttt{results.md} and the result files and are not repeated here.

\hypertarget{c.10-model-families-exp-1}{%
\subsection{C.10 Model families (Exp 1⁗)}\label{c.10-model-families-exp-1}}

\emph{Used in:} §4.3, the \emph{model families} paragraph; Table 2, row 8; Fig. 6; the abstract; §1.

\emph{Procedure.} The Exp 1′ procedure unchanged (\(W = 64\), ten hops, probes at \(k \in \{0, 1, 2, 5, 10\}\), pure sampling; nucleus sampling \(p = 0.9\) as in Exp 1″), all \(10\) pairs (\(160\) commitment and \(100\) surface trajectories per run), on \texttt{allenai/OLMo-2-0425-1B} (hub revision \texttt{a1847dff}, \(1{,}484{,}916{,}736\) parameters; \(16\) layers, width \(2048\), \(16\) heads) and \texttt{Qwen/Qwen2.5-1.5B} (revision \texttt{8faed761}, \(1{,}543{,}714{,}304\) parameters; \(28\) layers, width \(1536\), \(12\) heads with \(2\) key--value heads), both base models, both with RMS normalization and SiLU activations by their configuration files. Seeds as in Exp 1′ for pure sampling and as in Exp 1″ for nucleus. The initial-context token is \texttt{\textless{}\textbar{}endoftext\textbar{}\textgreater{}}, the document separator, in both. Specification, predictions and the one outcome that would change the paper were fixed on 2026-12-21 and 22 (\texttt{IDE-TASK-exp1e-model-families.md}); script \texttt{exp1e\_model\_families.py}; result files \texttt{exp1e\_*.json}.

\emph{Cross-machine check.} These runs were made on a different machine (Apple M4 Pro, 2 threads) from all earlier ones. Before them the Exp 1′ main arm of Pythia 160m was rerun there: the stored \(k = 0\) quantities (\(455\) values) are identical, \(128\) of \(130\) generated texts are byte-identical, every accuracy is equal and R1′--R3′ come out the same (\texttt{exp1e\_m4check.json}).

\emph{Readout on the numbers template.} The probe target is the first token of the value with its leading space. Both new tokenizers make that space a token of its own before a number, so in template C2 the two values of every pair share their first token (\(20\) of \(160\) commitment trajectories; no other template; not GPT-2 or Pythia). The runs stopped at this before the first main-arm trajectory, and the rule was fixed before any main-arm run (\texttt{DECISION-exp1e-C2.md}): a pair is scored on the first token at which its two targets differ, read after their shared prefix. Since the shared factor multiplies both probabilities, the comparison \(P(\text{own}) > P(\text{other})\) is the one made before. For OLMo-2 the distinguishing tokens are the whole numbers; for Qwen2.5 they are first digits only, which differ in all ten pairs. The rules and predictions are judged on all eight templates; without C2 (\(n = 140\)) commitment recovery at \(k = 0 / 1 / 2 / 5 / 10\) is \(0.986 / 0.650 / 0.529 / 0.507 / 0.486\) (OLMo-2, pure) and \(0.964 / 0.700 / 0.586 / 0.529 / 0.550\) (Qwen2.5, pure), and on C2 alone (\(n = 20\)) \(1.00 / 0.65 / 0.50 / 0.50 / 0.50\) and \(1.00 / 0.60 / 0.65 / 0.50 / 0.50\).

\emph{Table C10. Model families: pure and nucleus sampling, all pairs. Restated: own / other value restated by \(k = 10\). Topic: topic persistence at \(k = 1\) / \(10\).}

\begin{longtable}[]{@{}
  >{\raggedright\arraybackslash}p{(\columnwidth - 24\tabcolsep) * \real{0.2093}}
  >{\raggedright\arraybackslash}p{(\columnwidth - 24\tabcolsep) * \real{0.0698}}
  >{\raggedright\arraybackslash}p{(\columnwidth - 24\tabcolsep) * \real{0.0581}}
  >{\raggedright\arraybackslash}p{(\columnwidth - 24\tabcolsep) * \real{0.0581}}
  >{\raggedright\arraybackslash}p{(\columnwidth - 24\tabcolsep) * \real{0.0581}}
  >{\raggedright\arraybackslash}p{(\columnwidth - 24\tabcolsep) * \real{0.0581}}
  >{\raggedright\arraybackslash}p{(\columnwidth - 24\tabcolsep) * \real{0.0698}}
  >{\raggedright\arraybackslash}p{(\columnwidth - 24\tabcolsep) * \real{0.1279}}
  >{\raggedright\arraybackslash}p{(\columnwidth - 24\tabcolsep) * \real{0.1279}}
  >{\raggedright\arraybackslash}p{(\columnwidth - 24\tabcolsep) * \real{0.0581}}
  >{\raggedright\arraybackslash}p{(\columnwidth - 24\tabcolsep) * \real{0.0349}}
  >{\raggedright\arraybackslash}p{(\columnwidth - 24\tabcolsep) * \real{0.0349}}
  >{\raggedright\arraybackslash}p{(\columnwidth - 24\tabcolsep) * \real{0.0349}}@{}}
\toprule\noalign{}
\begin{minipage}[b]{\linewidth}\raggedright
run
\end{minipage} & \begin{minipage}[b]{\linewidth}\raggedright
commit \(k{=}0\)
\end{minipage} & \begin{minipage}[b]{\linewidth}\raggedright
\(k{=}1\)
\end{minipage} & \begin{minipage}[b]{\linewidth}\raggedright
\(k{=}2\)
\end{minipage} & \begin{minipage}[b]{\linewidth}\raggedright
\(k{=}5\)
\end{minipage} & \begin{minipage}[b]{\linewidth}\raggedright
\(k{=}10\)
\end{minipage} & \begin{minipage}[b]{\linewidth}\raggedright
surface \(k{=}10\)
\end{minipage} & \begin{minipage}[b]{\linewidth}\raggedright
restated
\end{minipage} & \begin{minipage}[b]{\linewidth}\raggedright
topic
\end{minipage} & \begin{minipage}[b]{\linewidth}\raggedright
loops
\end{minipage} & \begin{minipage}[b]{\linewidth}\raggedright
R1′
\end{minipage} & \begin{minipage}[b]{\linewidth}\raggedright
R2′
\end{minipage} & \begin{minipage}[b]{\linewidth}\raggedright
R3′
\end{minipage} \\
\midrule\noalign{}
\endhead
\bottomrule\noalign{}
\endlastfoot
OLMo-2, pure & 0.988 & 0.650 & 0.525 & 0.506 & 0.487 & 0.54 & 0.288 / 0.056 & 0.456 / 0.038 & 5/160 & no & no & yes \\
OLMo-2, nucleus & 0.988 & 0.606 & 0.613 & 0.569 & 0.537 & 0.51 & 0.250 / 0.075 & 0.506 / 0.031 & 7/160 & no & no & yes \\
Qwen2.5, pure & 0.969 & 0.688 & 0.594 & 0.525 & 0.544 & 0.53 & 0.206 / 0.013 & 0.438 / 0.044 & 4/160 & no & no & yes \\
Qwen2.5, nucleus & 0.969 & 0.688 & 0.606 & 0.562 & 0.519 & 0.53 & 0.275 / 0.044 & 0.425 / 0.019 & 9/160 & no & no & yes \\
\end{longtable}

\emph{Predictions.} P1, in-window recovery ≥ 0.90: \(0.988\), \(0.969\). P2, 95 \% Wilson interval at \(k = 5\) and at \(k = 10\) containing \(0.5\) with its upper end below \(0.65\), pure sampling: OLMo-2 \([0.430, 0.583]\) and \([0.411, 0.564]\); Qwen2.5 \([0.448, 0.601]\) and \([0.466, 0.619]\). P3, one-hop value in \([0.50, 0.75]\): \(0.650\), \(0.688\). P4, R3′: surface at \(k = 2 / 5 / 10\) is \(0.50 / 0.48 / 0.54\) and \(0.52 / 0.52 / 0.53\). P5, nucleus − pure at \(k = 1 / 2 / 5 / 10\), rounded to two decimals: \(-0.04 / +0.09 / +0.06 / +0.05\) and \(0.00 / +0.01 / +0.04 / -0.02\), with R2′ not met under nucleus sampling (\(0.537\), \(0.519\)). All met. On pairs 0--4 (\(n = 80\)) commitment recovery under pure sampling is \(0.988 / 0.675 / 0.525 / 0.537 / 0.487\) (OLMo-2) and \(0.963 / 0.662 / 0.537\) / \(0.500 / 0.512\) (Qwen2.5), every prediction is met, and P5 for OLMo-2 at \(k = 2\) is \(+0.10\), the edge of the band. Under nucleus sampling the intervals at \(k = 5\) and \(10\) are \([0.491, 0.643]\) and \([0.460, 0.613]\) (OLMo-2), \([0.485, 0.637]\) and \([0.442, 0.595]\) (Qwen2.5).

\emph{Restatement split (post hoc, descriptive; \texttt{exp1e\_conditional.py}).} Commitment recovery where the own value has been restated by the probe, and where it has not, with 95 \% Wilson intervals. OLMo-2, pure: \(k = 1\), restated \(0.927\) (\(n = 41\)), not restated \(0.555\) \([0.465, 0.641]\) (\(n = 119\)); \(k = 2\), \(0.591\) and \(0.500\). OLMo-2, nucleus: \(k = 1\), \(0.892\) (\(n = 37\)) and \(0.520\) \([0.433, 0.607]\); \(k = 2\), \(0.811\) and \(0.553\). Qwen2.5, pure: \(k = 1\), restated \(0.931\) (\(n = 29\)), not restated \(0.634\) \([0.548, 0.711]\) (\(n = 131\)); \(k = 2\), \(0.552\) and \(0.603\) \([0.518, 0.683]\); not restated at \(k = 5\) and \(10\), \(0.538\) \([0.453, 0.622]\) and \(0.551\) \([0.464, 0.635]\). Qwen2.5, nucleus: \(k = 1\), \(0.921\) (\(n = 38\)) and \(0.615\) \([0.526, 0.696]\) (\(n = 122\)); \(k = 2\), \(0.615\) and \(0.603\) \([0.514, 0.686]\); not restated at \(k = 5\) and \(10\), \(0.608\) \([0.519, 0.691]\) and \(0.552\) \([0.461, 0.639]\). \emph{Restated} is a literal match of the value in the generated text, so a paraphrase counts as not restated. For Qwen2.5 the not-restated trace at \(k = 1\) is present on and off the subject (\(0.68\), \(n = 41\), and \(0.61\), \(n = 90\), pure).

\emph{Family table and ambiguity arm (descriptive).} Accuracy − 0.5 at \(k = 1 / 2 / 5 / 10\) on pairs 0--4: OLMo-2 \(+0.175 / +0.025 / +0.037 / -0.013\), Qwen2.5 \(+0.162 / +0.037 / 0.000 / +0.012\); the slopes of \(\log(\text{accuracy} - 0.5)\) against \(\log k\) rest on two or three points near chance (\(-0.88\), \(-2.12\)) and are not read (\texttt{exp1e\_family.json}). Ambiguity arm, own-side fraction at \(k = 1 / 2 / 5 / 10\): OLMo-2, \(X_A\) \(0.68 / 0.71 / 0.70 / 0.70\) and \(X_B\) \(0.65 / 0.61 / 0.64 / 0.52\); Qwen2.5, \(X_A\) \(0.84 / 0.96 / 0.88 / 0.88\) and \(X_B\) \(0.55 / 0.57 / 0.52 / 0.50\).

\emph{Deviations.} The ambiguity arms were run before the main arms, which were waiting for the decision on C2. Two threads were used. The total-variation readout for the C2 pairs is computed after the shared prefix, the value at the probe position kept alongside. One ambiguity run failed while writing its result file and was rerun from scratch.

\section*{Acknowledgements}
We thank Jeonghoon Kim for the arXiv endorsement and Suvrat Raju for drawing our attention to [49]. Claude (Anthropic) was used as an assistant in drafting, in checking derivations and numbers, and in the reference audit; all derivations, runs, results and text were checked and are the responsibility of the authors.
\section*{Data availability}
Code, result files, figure scripts and the pre-registered task specifications are at https://github.com/ronyellin1/Rate-Vs-Class.

\end{document}